\pdfoutput=1
\documentclass[letterpaper]{article}
\usepackage[preprint]{aaai2027}
\usepackage[hyphens]{url}
\usepackage{graphicx}
\usepackage{natbib}
\usepackage{caption}
\usepackage{subcaption}
\usepackage{booktabs}
\usepackage{amsmath,amssymb}
\usepackage{dsfont}
\usepackage{algorithm}
\usepackage{algpseudocode}
\usepackage{siunitx}
\newcommand{\vect}[1]{\boldsymbol{#1}}
\newcommand{\R}{\mathbb{R}}
\newcommand{\second}[1]{\underline{#1}}
\newcommand{\papertitle}{PhysLift: Monocular 3D Tennis Trajectory
Reconstruction with Event-Conditioned Physical Constraints}

\title{\parbox{0.75\textwidth}{\centering\papertitle}}
\newcommand{\dataemail}{jasper.liu@cedarobo.com}
\copyrighttext{Accepted at the 41st AAAI Conference on Artificial Intelligence (AAAI-27).}

\author{
    Hongkang Cui\textsuperscript{\rm 1,\rm 2},
    Kaiyan Zhang\textsuperscript{\rm 1,\rm 3}\corresponding,
    Jianwei Liu\textsuperscript{\rm 1}
}
\affiliations{
    \textsuperscript{\rm 1}Shenzhen Cedarobo Technology Co., Ltd.\\
    \textsuperscript{\rm 2}Harbin Institute of Technology, Shenzhen\\
    \textsuperscript{\rm 3}The University of Hong Kong\\
    cuihongkang@stu.hit.edu.cn, kyzhang@connect.hku.hk, \dataemail
}

\begin{document}

\AddToHookNext{shipout/foreground}{%
    \put(0.75in,-1.02in){\includegraphics[width=1.50in]{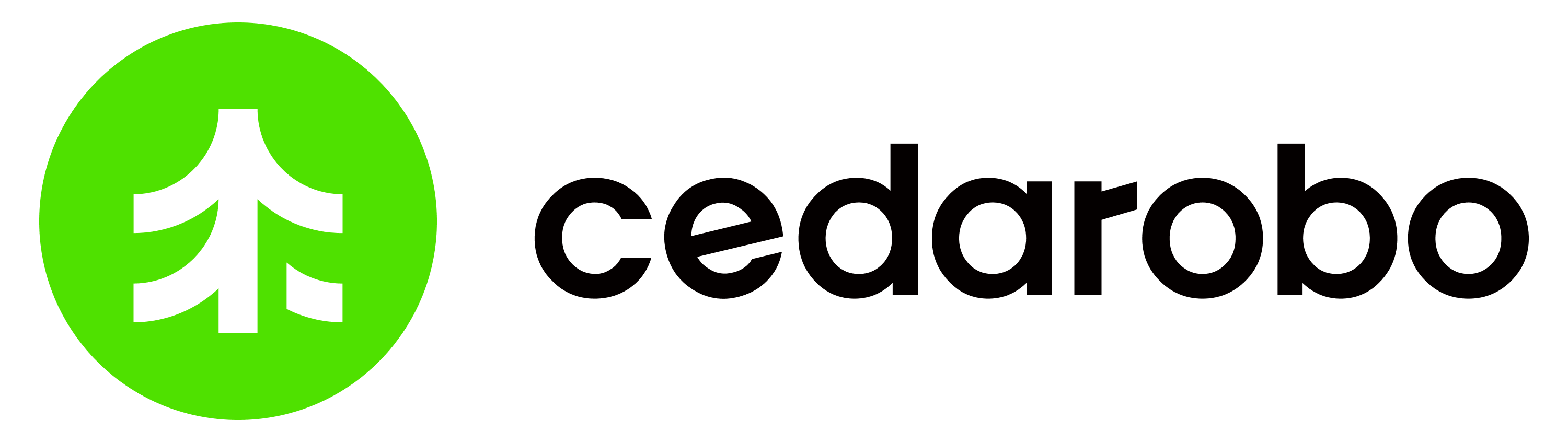}}%
}
\maketitle
\thispagestyle{plain}

\begin{abstract}
Reconstructing the 3D tennis ball trajectory from monocular broadcast video can support coaching, analytics, and assistive officiating. However, monocular reconstruction is fundamentally challenged by depth ambiguity along the camera's viewing direction: the same 2D trajectory may correspond to substantially different 3D trajectories.
Bounce and racket-hit events provide physical anchors that help constrain this ambiguity.
Building on this insight, we propose PhysLift, which integrates constraints from bounce and racket-hit events with ball-flight physics to refine the 3D trajectory predicted by the 2D-to-3D lifting network.
Progress on this task, however, is further limited by the lack of 3D ground truth: existing tennis ball datasets provide only 2D annotations and thus do not support direct evaluation of 3D reconstruction accuracy.
To address this limitation, we collect the first public tennis dataset with per-frame 3D ball ground truth: 156 real ball tracks triangulated by a multi-camera motion-capture system.
We further construct a simulated dataset of 30{,}000 rallies from the physical parameters of these real ball tracks.
PhysLift attains mean 3D position errors of 0.641\,m on real and 0.137\,m on synthetic rallies, achieving state-of-the-art accuracy among existing methods.
\end{abstract}

\section{Introduction}

Reconstructing the 3D trajectories of tennis balls is crucial for both quantitative tennis analysis and downstream embodied robotics: coaching, match analytics, and assistive officiating all rest on three-dimensional quantities such as ball speed, bounce height, and where a shot lands, while recent work on humanoid racket sports further relies on 3D ball trajectories reconstructed from match videos to train ball-conditioned motion priors for robot control~\citep{zhang2026bamp}. Such quantities are measured today only at the few venues equipped with dedicated multi-camera systems such as Hawk-Eye~\citep{owens2003hawkeye}. These systems are expensive and operationally complex: they require an array of synchronized high-frame-rate cameras, precise on-site calibration, and dedicated staff to run them.

Monocular broadcast video, in contrast, is easy to obtain. Two-dimensional perception of such footage is by now mature. Heatmap-based trackers from TrackNet~\citep{huang2019} to TrackNetV3~\citep{chen2023tracknetv3} localize a small, fast, often blurred ball reliably; learning-based sports-field models detect the court landmarks~\citep{homayounfar2017field,nie2021field}; and standard calibration turns those landmarks into a camera pose and the playing plane~\citep{farin2004calibration,pulli2012opencv}. Together, these components determine the camera ray corresponding to each ball detection and recover the metric court plane, but they do not determine where an airborne ball lies along that ray.

Monocular 3D reconstruction has one hard problem: depth ambiguity. A 2D detection only tells us that the ball lies somewhere along a camera ray, not how far along it. Broadcast video makes this worse: the camera looks down the length of the court from behind one baseline, so a large part of the ball's motion runs along this ray rather than across it. In our experiments (Table~\ref{tab:main-comparison}), a baseline whose optimizer minimizes reprojection directly attains 2.0\,px on real rallies while its along-ray error reaches 2.7\,m, and the along-ray component dominates the position error of every method we evaluate. The principal challenge is not fitting the observed image track but resolving the weakly observed motion along the camera ray.

Existing routes each leave part of this open (Section~\ref{sec:related}), and fall into two broad families. The first fits a flight model to the observed 2D track by optimization, driving reprojection error low by construction; but low 2D error does not imply accurate 3D recovery, and on real rallies (Table~\ref{tab:main-comparison}) this family attains the lowest reprojection error of any method we evaluate while incurring by far the largest along-ray depth error. The second strategy learns to lift the observed sequence directly into metric 3D coordinates. The 2D-to-3D lifting network provides a substantially better depth estimate, but its output is governed by the training distribution and is not explicitly constrained to satisfy either the observed image track or the piecewise free-flight dynamics of a rally, so it shows higher reprojection error. This error cannot be fixed by a naive physical correction: appending a generic gravity-and-drag fit degrades accuracy on real rallies. This degradation has two causes. First, such a fit locates its events from the geometry of the trajectory itself, so observation noise makes the detected events imprecise and produces missed and spurious events, which in turn yields implausible segments and a less accurate fit. Second, minimizing 2D reprojection error alone leaves the known contact height at a bounce unused, so the fitted trajectory can still drift along the viewing ray.

The validity of free-flight physics suggests that contact events must play a central role. Bounce and hit events happen throughout a rally, and they naturally break its trajectory into free-flight pieces. Such pieces are needed because the ball's velocity changes sharply across a hit or a bounce, so event information is necessary before physics can be applied to each piece. More importantly, a bounce happens at a known height, so its 2D position and the calibrated camera together fix a single 3D point.

However, detecting tennis events poses a substantial challenge: bounces and hits are distributed very sparsely along a rally, so a network trained with frame-level supervision detects them unreliably (Appendix~\ref{app:extra-abl}). We therefore propose a bounce-and-hit network (BHNet), which replaces each sparse event label with a Gaussian target spread over adjacent frames and thereby improves both the accuracy and the robustness of event detection.

\begin{figure*}[t]
    \centering
    \includegraphics[width=\textwidth]{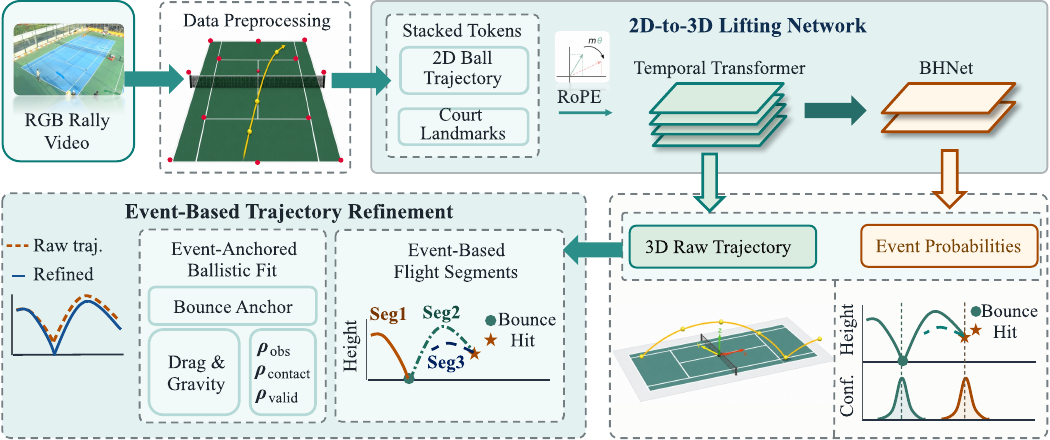}
    \caption{Overview of PhysLift. 
    The 2D-to-3D lifting network takes the detected 2D ball trajectory and image-plane court landmarks as input and models temporal context with RoPE. BHNet predicts bounce and racket-hit events from backbone features. 
    The ETR uses the raw 3D trajectory, detected events, and camera calibration for an event-anchored ballistic fit.}
    \label{fig:overview}
\end{figure*}

Using these events effectively, however, requires an optimization that balances the event information against the raw predicted trajectory, the 2D reprojection error, and the gravity-and-drag flight model. We design event-based trajectory refinement (ETR), which segments the rally at the detected events and optimizes each segment under several well-motivated objectives. The two components together form PhysLift (Fig.~\ref{fig:overview}), which effectively improves trajectory reconstruction accuracy and achieves state-of-the-art performance.

\textbf{Contributions.} We make four contributions:
\begin{enumerate}
    \item \textbf{PhysLift.} A 2D-to-3D lifting framework that reconstructs metric 3D tennis ball trajectories from monocular video using tennis events and flight physics.
    \item \textbf{BHNet.} A network that detects the frames where the ball bounces or is hit. Such frames are rare, so we train it with Gaussian targets instead of single-frame labels, which makes detection more accurate and more robust.
    \item \textbf{ETR.} An optimization framework that combines the detected bounces and hits, the 2D reprojection error, and the raw predicted trajectory. It improves the 3D accuracy of the reconstructed trajectory and substantially reduces its 2D reprojection error.
    \item \textbf{RTT and STT.} We release two datasets. Real Tennis Trajectory (RTT) is the first public tennis dataset with per-frame 3D ball ground truth: 156 real ball tracks, calibrated and triangulated by multi-view geometry. Synthetic Tennis Trajectory (STT) provides 30{,}000 simulated rallies generated from the physical parameters of RTT.
\end{enumerate}

\section{Related Work}
\label{sec:related}

\textbf{Monocular 3D ball trajectory reconstruction.} Lifting a projectile from a single view is ill-posed, with restrictive conditions for uniqueness~\citep{ribnick2009}, so every method imports an outside constraint. Traditional systems fit hand-designed geometry and physics to the observed 2D track: impose free-flight dynamics and solve for the trajectory whose reprojection matches the observed track~\citep{chen2009basketball}, an optimization view recently revisited by \citet{whereistheball2025}; pin the trajectory to a surface of known height, in racket sports almost always the bounce point~\citep{chen2021elc,gossard2025tt3d}; or infer depth from apparent size, which a few-pixel broadcast tennis ball does not support~\citep{calandre2021tabletennis}. Driving reprojection error low by construction, however, leaves the along-ray direction weakly constrained. Learning-based methods instead regress the lift, drawing supervision from simulation because 3D-annotated broadcasts are scarce~\citep{tobin2017domain}: \citet{kienzle2025} infer table-tennis spin and 3D trajectory from a 2D track and table keypoints, \citet{kienzle2025uplifting} harden the front end against imperfect real detections, TT4D~\citep{rahmanian2026tt4d} scales a lift-first per-frame pipeline into a large reconstructed dataset, and SynthNet~\citep{ertner2024synthnet}, closest to our domain, reconstructs monocular tennis trajectories with a GRU event detector and per-shot initial-condition regression. PhysLift combines the two: a per-frame lifted trajectory initializes an event-conditioned piecewise flight model fitted at test time, with the contact anchor established at inference rather than assumed of every rally. This line has also largely assessed real-footage accuracy by 2D reprojection, which is only weakly sensitive to along-ray displacement. Yet emerging downstream consumers such as ball-conditioned motion priors for humanoid racket sports~\citep{zhang2026bamp}, which align reconstructed 3D ball trajectories with human motion from match videos to guide stroke selection and swing timing, depend directly on accurate metric 3D ball states rather than image-plane alignment; we therefore report along-ray and transverse error separately.

\textbf{Contact-event detection.} A piecewise-physical model must first locate the contacts, an action-spotting problem whose extreme imbalance---a handful of event frames per long sequence---makes frame-level supervision unreliable~\citep{giancola2018soccernet}. TTNet~\citep{voeikov2020ttnet} shares one network for ball localization and event spotting in table tennis. SynthNet~\citep{ertner2024synthnet} runs a GRU over the 2D track and line-calling systems read the bounce off a discontinuity in it~\citep{chen2021elc}, so both inherit its local artifacts. We instead predict bounce and hit events from temporally aggregated features, within the keypoint-heatmap tradition~\citep{law2018cornernet}, and use them to decide where physical refinement is valid.

\textbf{Physics-based trajectory refinement.} Physics enters a learning-based estimator by embedding a differentiable integrator in the learning loop~\citep{belbuteperes2018}, by penalizing violations of a governing equation in the loss~\citep{raissi2019pinn}, or by fitting a constrained physical model to a kinematic estimate as post-processing, as PhysCap~\citep{shimada2020physcap} does for monocular human motion. SynthNet~\citep{ertner2024synthnet} shows why the choice matters: training through iterative integration proved unstable, so it supervises initial conditions directly and leaves its inference-time rollout exposed to any error in them. PhysLift takes the last route, posing refinement as a nonlinear least-squares problem in the spirit of bundle adjustment~\citep{triggs2000bundle} over a reduced flight model of gravity and aerodynamic drag~\citep{cross2014}. Spin is left as model mismatch: it is unmeasured in our real ground truth, and accurate measurement requires dedicated sensing~\citep{gossard2024eventspin}.

\section{Method}
\label{sec:method}

\subsection{Problem Formulation}
\label{sec:problem}

Given a raw monocular tennis video, the task is to estimate the ball's 3D position at every frame and reconstruct its 3D trajectory. 
Formally, the input is a clip $\mathcal{I}=\{(I_i,t_i)\}_{i=1}^{T}$ of image frames $I_i$ with timestamps $t_i$, and the output is a per-frame trajectory $\hat{\vect{p}}_{1:T}\in\R^{T\times3}$. 
As illustrated in Fig.~\ref{fig:court} (Appendix~\ref{app:method-figs}), we represent each 3D ball position as $\vect{p}_i=(x_i,y_i,z_i)^\top\in\R^3$ in a court-fixed world frame centered at the court center.
We orient the $z$-axis vertically upward and align the $x$-axis with the court length, with positive $x$ pointing toward the baseline opposite the camera. 
We align the $y$-axis with the court width, parallel to the net, and choose its positive direction to form a right-handed coordinate system.

\subsection{Data Preprocessing}
\label{sec:preprocessing}

We preprocess each raw video to obtain the two inputs of the 2D-to-3D lifting network. First, a 2D ball detector localizes the ball in every frame; we use TrackNetV3~\citep{chen2023tracknetv3} and normalize its image-plane center $(X_i,Y_i)$ by the source frame size $W\times H$ to obtain the track entry $\vect{u}_i=(X_i/W,Y_i/H)$. Second, standard court-keypoint localization and calibration~\citep{farin2004calibration,pulli2012opencv} recover the intrinsics $\vect{K}$ and extrinsics $(\vect{R}_c,\vect{t}_c)$ by perspective-n-point from the visible landmarks of Fig.~\ref{fig:court} in each frame, and the recovered camera projects all 13 landmarks back into the image as the normalized locations $\bar{\vect{C}}\in\R^{13\times2}$. Concatenating the two gives the per-frame input vector,
\begin{equation}
    \vect{x}_i=\left[\vect{u}_i^\top,\,
    \operatorname{vec}(\bar{\vect{C}})^\top\right]^\top .
    \label{eq:input-vector}
\end{equation}

\subsection{Trajectory Lifting and Event Detection}
\label{sec:architecture}

\subsubsection{2D-to-3D Lifting Network.}
Given the per-frame input vectors $\vect{x}_{1:T}$, we next lift the 2D ball observations into a sequence of court-frame 3D positions $\hat{\vect{p}}^{\,\mathrm{net}}_{1:T}$. 
We use a Transformer~\citep{vaswani2017} 2D-to-3D lifting network following the paradigm of \citet{kienzle2025uplifting}.
We first embed each input vector into a token sequence $\vect{e}_i=f_{\mathrm{emb}}(\vect{x}_i)$.
To model temporal context across the clip, we pass the token sequence through a Transformer encoder with rotary positional encoding (RoPE)~\citep{su2021roformer} to obtain per-frame contextual features $\vect{h}_{1:T}=f_{\mathrm{enc}}(\vect{e}_{1:T})$.
Finally, a per-frame regression head $f_{\mathrm{pos}}$ maps each contextual feature to normalized 3D coordinates, which are rescaled to obtain the metric court-frame position $\hat{\vect{p}}^{\,\mathrm{net}}_i$:
\begin{equation}
    \tilde{\vect{p}}_i = f_{\mathrm{pos}}(\vect{h}_i), \qquad
    \hat{\vect{p}}^{\,\mathrm{net}}_i = \tilde{\vect{p}}_i \odot \vect{n}.
    \label{eq:position-head}
\end{equation}
Here $\vect{n}=[\ell_c,\,w_c,\,h_0]^\top$ stacks the court half-length $\ell_c$, half-width $w_c$, and vertical scale $h_0$, while $\odot$ and $\oslash$ denote elementwise multiplication and division.

\subsubsection{Bounce and Hit Event Detection.}
\label{sec:events}
Although the 2D-to-3D lifting network produces a 3D trajectory, it does not explicitly use event information, and its prediction may therefore exhibit framewise jitter and depth drift.
We therefore detect the contacts explicitly, to provide physical structure for subsequent trajectory refinement.
Free-flight dynamics hold only between contacts, so bounce and racket-hit events partition a rally into successive free-flight segments. 
The two event types also play different geometric roles: a bounce occurs at the known ball-center contact height and can therefore serve as a metric depth anchor, whereas a racket hit occurs at an unknown height and only delimits adjacent free-flight segments.
To detect both event types, we introduce BHNet, which attaches one MLP head $f_q$ for each $q\in\{\mathrm{b},\mathrm{h}\}$ (bounce and racket hit) to the backbone of the 2D-to-3D lifting network.

Each head reads the same per-frame contextual feature $\vect{h}_i$ as the position head, but through a stop-gradient, so that the event objective does not reshape the features used for 2D-to-3D lifting. 
Each head emits two channels per frame as shown in Fig.~\ref{fig:bhnet} (Appendix~\ref{app:method-figs}): a heatmap logit $\ell_i^q$, whose sigmoid $\gamma_i^q$ is the contact confidence, and a time-to-event estimate $d_i^q$:
\begin{equation}
    \begin{aligned}
        \begin{bmatrix}
            \ell_i^q\\ d_i^q
        \end{bmatrix}
        &=f_q\left(\operatorname{stopgrad}(\vect{h}_i)\right),
        \qquad q\in\{\mathrm{b},\mathrm{h}\},\\
        \gamma_i^q&=\operatorname{sigmoid}(\ell_i^q).
    \end{aligned}
    \label{eq:event-head}
\end{equation}

Both channels exist because contacts are sparse: a rally contains only a few contact frames, so a hard binary target would leave almost no positive frames to learn from. The training objectives below therefore spread each contact over a short window in the confidence channel and supervise the time-to-event channel densely. At inference, we decode events from the confidences $\gamma_i^q$ alone (Algorithm~\ref{alg:segmentation}); the time-to-event channel serves purely as a training-time auxiliary signal.

\subsubsection{Training Objectives.}
\label{sec:losses}
We train the lifting and event modules with separate losses.

\paragraph{Per-frame 2D-to-3D lifting objective.}

Let $\vect{p}_i^*$ denote the simulated position target. Dividing each axis by its scale $\vect{n}$ makes the per-axis residuals comparable. The position loss is the mean squared error:
\begin{equation}
    \mathcal{L}_{\mathrm{pos}}
    =\frac{1}{T}
    \sum_{i=1}^{T}
    \left\|
    \tilde{\vect{p}}_i-\vect{p}_i^*\oslash\vect{n}
    \right\|_2^2 .
    \label{eq:position-loss}
\end{equation}

\paragraph{Event objectives.}

We derive two per-frame targets from the contact times. The first is a Gaussian heatmap $h_i^{q*}$, which spreads each contact over a short temporal window so that nearby frames also act as positives. The second is a time-to-event value $d_i^{q*}$, the time from frame $i$ to its nearest contact, taken positive when the contact is still ahead and negative once it has passed. To define both, let $\mathcal{T}_q$ be the set of ground-truth contact times of event type $q$ and, when $\mathcal{T}_q\ne\varnothing$, let $\tau_i^{q,\mathrm{near}}$ be the contact time in $\mathcal{T}_q$ closest to $t_i$:
\begin{equation}
    \begin{aligned}
        h_i^{q*}
        &=\begin{cases}
            \displaystyle\max_{\tau\in\mathcal{T}_q}
            \exp\!\left[-\dfrac{(t_i-\tau)^2}{2\sigma_e^2}\right],
            & \mathcal{T}_q\ne\varnothing,\\
            0, & \mathcal{T}_q=\varnothing,
        \end{cases}\\
        d_i^{q*}
        &=\begin{cases}
            \tau_i^{q,\mathrm{near}}-t_i,
            & \mathcal{T}_q\ne\varnothing,\\
            0, & \mathcal{T}_q=\varnothing.
        \end{cases}
    \end{aligned}
    \label{eq:heatmap}
\end{equation}
The width $\sigma_e=0.04\,\mathrm{s}$ keeps each heatmap peak localized; when no event of type $q$ occurs, $d_i^{q*}=0$ is a placeholder that the mask below excludes from the loss. The heatmap weight $w_i^q=1+\alpha h_i^{q*}$ with $\alpha=9$ emphasizes the rare near-contact frames, and the mask $a_i^q=\mathds{1}[\mathcal{T}_q\ne\varnothing,\,|d_i^{q*}|\le H_e]$ restricts timing supervision to frames within $H_e=0.30\,\mathrm{s}$ of the nearest contact---a horizon deliberately wider than $\sigma_e$, so that the timing signal reaches frames the narrow heatmap barely covers.

With these targets, the heatmap loss is a weighted mean squared error and the timing loss a masked SmoothL1 with transition $\beta=0.05\,\mathrm{s}$:
\begin{equation}
    \mathcal{L}_{\mathrm{hm}}^q
    =\frac{
        \sum_i w_i^q(\gamma_i^q-h_i^{q*})^2
    }{
        \max\left(\sum_i w_i^q,1\right)
    }.
    \label{eq:hm_loss}
\end{equation}
\begin{equation}
    \begin{aligned}
        \mathcal{L}_{\mathrm{tte}}^q
        &=\frac{
            \sum_i a_i^q\,
            \operatorname{SmoothL1}_{\beta}
            (d_i^q-d_i^{q*})
        }{
            \max\left(\sum_i a_i^q,1\right)
        },\\
        \mathcal{L}_{q}
        &=\mathcal{L}_{\mathrm{hm}}^q
        +\mathcal{L}_{\mathrm{tte}}^q .
    \end{aligned}
    \label{eq:tte-loss}
\end{equation}
The $\max(\cdot,1)$ denominators guard against batches with no valid frames, and the network's estimate $d_i^q$ is expressed in seconds, matching its target. All four constants ($\sigma_e$, $H_e$, $\alpha$, $\beta$) are common settings fixed from experience and were not tuned per split. Instantiating $\mathcal{L}_q$ for the two event types yields the bounce and hit losses $\mathcal{L}_{\mathrm{b}}$ and $\mathcal{L}_{\mathrm{h}}$ used below.

\paragraph{Two-stage training.}
Although BHNet reads the backbone features through a stop-gradient, we found in practice that training the event heads jointly still interferes with the lifting network and degrades its position predictions (Appendix~\ref{sec:exp-ablate-train}). We therefore train the two modules in sequence. We first train the lifting network on the synthetic dataset (Section~\ref{sec:exp-data}) using only $\mathcal{L}_{\mathrm{pos}}$. We then freeze the entire lifting network and optimize only BHNet with
\begin{equation}
      \mathcal{L}_{\mathrm{event}}
      =\mathcal{L}_{\mathrm{b}}
      +\mathcal{L}_{\mathrm{h}}.
      \label{eq:event-loss}
\end{equation}

\subsection{Event-Based Trajectory Refinement}
\label{sec:decoder}

\begin{figure}[t]
    \centering
    \includegraphics[width=\columnwidth]{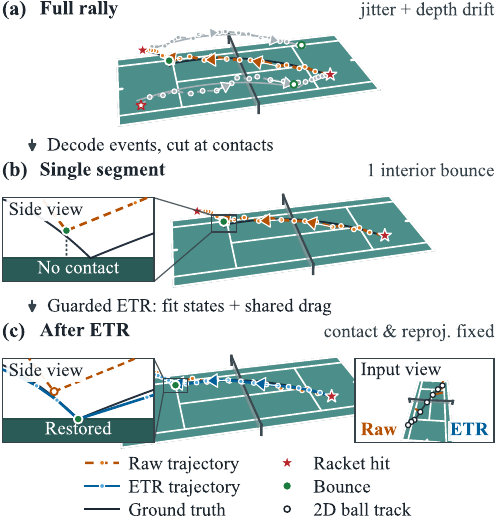}
    \caption{Guarded ETR on a real rally. (a)~The raw network trajectory shows framewise jitter and depth drift. (b)~Decoded events partition the rally; on the shown segment the raw track misses the ground contact at the interior bounce. (c)~ETR fits the segment states with a shared drag coefficient, restoring that contact. Insets: side and input camera views.}
    \label{fig:event-based-refinement}
\end{figure}

Event-based trajectory refinement (ETR) combines four complementary sources of information. Calibrated image evidence constrains motion transverse to the viewing rays, and the neural trajectory supplies an along-ray depth prior. Decoded bounces and hits partition the sequence; only retained bounces provide metric anchors. Gravity-and-drag dynamics couple observations within each flight segment (Fig.~\ref{fig:event-based-refinement}). None suffices alone: the lifting network does not enforce cross-frame motion, while free-flight fitting from monocular reprojection remains weakly constrained in depth. ETR therefore re-estimates the trajectory as event-delimited piecewise free flight, reducing framewise jitter and depth drift without changing the network. With intrinsics $\vect{K}$ and world-to-camera extrinsics $(\vect{R}_c,\vect{t}_c)$, the perspective projection
\begin{equation}
    \begin{aligned}
        \Pi(\vect{p})
        &=\pi\left(\vect{K}
        (\vect{R}_c\vect{p}+\vect{t}_c)\right),\\
        \pi([a,b,c]^\top)
        &=[a/c,b/c]^\top
    \end{aligned}
    \label{eq:projection}
\end{equation}
relates a candidate 3D trajectory to the observed image track. Here $\vect{p}$ is a court-frame 3D point, the bracketed term $\vect{K}(\vect{R}_c\vect{p}+\vect{t}_c)$ gives its camera-space coordinates $[a,b,c]^\top$, and $\pi$ divides them by the depth $c$ to yield the pixel location.

\subsubsection{Event Decoding and Segment Initialization.}

Events are decoded from the heatmap channels alone: over the visible-frame set $\mathcal{V}$, per-frame logits become confidences, and event-wise non-maximum suppression retains bounce and hit candidates, whose peak confidences we write $\gamma_s^{\mathrm{b}}$ and $\gamma_s^{\mathrm{h}}$. Ordered together with the first and last visible frames, the retained contacts form the boundaries $\{\tau_s\}_{s=1}^{S+1}$ of $S$ flight segments. Each boundary knot is initialized by its geometric constraint: a bounce knot by intersecting the camera ray through its observed pixel with the ball-center contact plane, whose height $z_{\mathrm{ball}}$ is that of the ball center rather than the ground plane $z=0$; a hit knot from the raw neural trajectory. The intersection only initializes the bounce knot: during optimization the knot stays free, and its contact height is retained through a soft ground residual instead of a hard constraint. Algorithm~\ref{alg:segmentation} (Appendix~\ref{app:etr-details}) states the full procedure, including the gravity-corrected secant that initializes each segment velocity.

Each segment $s$ starts from a state $\vect{y}_s=[\vect{r}_s(\tau_s)^\top,\allowbreak\vect{v}_s(\tau_s)^\top]^\top\in\R^6$, i.e., the position and velocity at its start time $\tau_s$. These states are free optimization variables, not network outputs. When the time argument is omitted, $\vect{r}_s$ and $\vect{v}_s$ mean their values at $\tau_s$; we also write $s(i)$ for the segment containing frame $i$, so that $\vect{r}(t_i)$ denotes $\vect{r}_{s(i)}(t_i)$.

\subsubsection{Gravity-and-Drag Dynamics.}

To restrict the degrees of freedom introduced by segmentwise fitting, ETR uses the reduced flight model
\begin{equation}
    \dot{\vect{r}}_s(t)=\vect{v}_s(t),\qquad
    \dot{\vect{v}}_s(t)=\vect{g}
    -\bar{k}_d\|\vect{v}_s(t)\|_2\vect{v}_s(t).
    \label{eq:ode}
\end{equation}
Here $\vect{g}=[0,0,-9.81]^\top\,\mathrm{m\,s^{-2}}$. All segments in a rally share one drag variable $k_d$, and the integrator receives its clipped value $\bar{k}_d$ at each residual evaluation. Its initial value and clipping range were estimated offline from the real rally trajectories we collected rather than tuned per sequence, and are stated with the other constants in Appendix~\ref{app:etr-details}.

\subsubsection{Event-Anchored Ballistic Fit.}
\label{sec:refine}

The event partition and gravity-and-drag rollouts define a compact piecewise-ballistic trajectory, while image observations, neural depth, and detected contacts constrain complementary aspects of that trajectory. ETR jointly estimates all segment states and the shared drag coefficient through three residual operators: observation, contact, and validity. These are functional parts of one fit:
\begin{equation}
    \begin{aligned}
        \vect{x}
        &=\operatorname{col}(\vect{r}_1,\vect{v}_1,\ldots,
        \vect{r}_S,\vect{v}_S,k_d)
        \in\R^{6S+1},\\
        \vect{x}^{\star}
        &=\arg\min_{\vect{x}}\ \frac{1}{2}\Big(
        \|\vect{\rho}_{\mathrm{obs}}(\vect{x})\|_2^2
        +\|\vect{\rho}_{\mathrm{contact}}(\vect{x})\|_2^2 \\
        &\qquad\qquad\qquad
        +\|\vect{\rho}_{\mathrm{valid}}(\vect{x})\|_2^2
        \Big).
    \end{aligned}
    \label{eq:refinement-objective}
\end{equation}
With $\operatorname{col}$ stacking its arguments into one vector, the $6S+1$ variables---$23.4$ on average and $13$--$43$ across our evaluation sequences---are estimated jointly.

Two applicability guards determine whether this fit is used: an interior bounce must provide a metric ground anchor, and the resulting along-ray correction must remain within a fixed threshold; otherwise, the raw network trajectory is retained (Appendix~\ref{app:etr-guards}).

Each operator is soft and normalizes its coordinates to SI units or pixels. The \emph{observation} operator fuses the two complementary measurement directions of a monocular camera: over the visible frames it penalizes, in pixels, the discrepancy between the projected candidate $\Pi(\vect{r}(t_i))$ and the observed track, which constrains transverse motion, and in meters the along-ray discrepancy between the candidate and the network prediction $\hat{\vect{p}}^{\,\mathrm{net}}_i$, which supplies the otherwise weakly observed depth. Its depth scale $\sigma_{\mathrm{depth},s}$ is not fixed but grows with the segment's median raw reprojection discrepancy, so segments whose network prediction conflicts with the image evidence may move farther along their viewing rays.

The \emph{contact} operator enforces physical consistency at segment boundaries. Every interior boundary contributes a position-continuity term; each retained interior bounce adds a bounce map requiring contact height $z_{\mathrm{ball}}$, preserved horizontal velocity, and vertical velocity reversed with a fixed restitution, weakened for uncertain bounces by the decoded confidence $\gamma_s^{\mathrm{b}}$. A hit boundary keeps only position continuity, because a racket stroke may change the velocity arbitrarily.

The \emph{validity} operator carries no measurement information and acts only as a feasibility guard. Its coordinates are one-sided normalized violations of flight, segment-start, and hit-support inequalities---the ball staying above the court and inside the playing area, speeds and stroke heights staying physically plausible---plus a Gaussian prior on the shared drag coefficient; they vanish wherever the trajectory is admissible and grow linearly with the violation.

One configuration is used for every sequence and both evaluation splits. Appendix~\ref{app:etr-details} states each operator in full, along with the depth schedule, the bounce restitution and confidence mappings, the inequality set, and every normalization scale; Appendix~\ref{sec:exp-ablate-refine} reports sensitivity to the principal ones.

\section{Experiments}

\subsection{Experiment Setup}
\label{sec:exp-setup}
PhysLift is trained on STT in the two stages of Section~\ref{sec:losses}, with the full configuration given in Appendix~\ref{app:impl}. We compare against four baselines on the same evaluation splits: three are learning-based methods, which we retrain on the STT dataset, and the fourth (TT3D; \citealp{gossard2025tt3d}) is training-free. \textbf{Uplifting}~\citep{kienzle2025uplifting} is the per-frame lifting architecture on which our 2D-to-3D lifting network is based; we evaluate its raw outputs. \textbf{TT4D}~\citep{rahmanian2026tt4d} is a single-stage per-frame reconstruction baseline; since no official implementation is publicly available, we re-implemented it based on the methodological description provided in the original paper and evaluate its raw outputs. \textbf{SynthNet}~\citep{ertner2024synthnet}, retrained on the STT dataset, predicts per-stroke initial conditions, refines them with a reprojection fit, and then integrates them into ball trajectories. \textbf{TT3D}~\citep{gossard2025tt3d} is a training-free test-time optimization baseline that anchors each bounce by ray--ground intersection; we evaluate it with ground-truth bounce times. Section~\ref{sec:exp-ablate-ode} additionally compares ETR against generic geometric ODE fitting on the same backbone.

\subsection{Datasets}
\label{sec:exp-data}
\textbf{Synthetic Tennis Trajectory (STT).} We generate STT with a MuJoCo rally simulator~\citep{todorov2012} that models gravity, quadratic drag, spin-dependent Magnus acceleration, angular damping, ball--court and ball--net contacts, and racket strokes. Launch conditions and aerodynamic parameters are calibrated to the RTT trajectories described below; each 100\,fps rally contains an opening feed followed by 2--4 simulated racket returns. For each sampled rally window, we draw a broadcast-style pinhole camera and project the ground-truth 3D ball centers and 13 court landmarks into normalized image coordinates; Appendix~\ref{app:stt-details} gives the complete physical parameters, RTT calibration procedure, stroke and camera distributions, seeds, split construction, and filtering rules. STT contains 30{,}000 rallies split by rally into 70\% / 10\% / 20\% train/validation/test, with per-frame position, velocity, spin, bounce, and hit labels. Its scale, spin supervision, and RTT-calibrated physics provide training signals unavailable from real motion capture while narrowing the synthetic-to-real gap.

\textbf{Real Tennis Trajectory (RTT).} The RTT dataset obtains ground truth on real rallies from a multi-camera motion-capture system at an instrumented venue: the ball center is triangulated from the calibrated views at 50\,fps, with all four cameras covering each frame and a median reprojection error of 1.95\,px. The capture rig, its calibration, and the triangulation are described in Appendix~\ref{app:realgt}. The recordings span 22.6\,min in total and contain 156 ball tracks with 73{,}719 valid tracked-ball frames; Appendix~\ref{app:realgt} gives the track filtering and rally segmentation rules. Because multi-view geometry recovers only the 3D positions of the ball, we enrich the triangulated tracks with two further annotations. First, we manually label the keyframes at which the ball bounces or is hit, taking local minima of the vertical trajectory as initial bounce candidates. Second, we estimate per-frame velocities by finite differences of the triangulated positions.

\paragraph{Data availability.}
To request access to RTT or STT, email Jianwei Liu at \dataemail.

\subsection{Evaluation Metrics}
\label{sec:exp-metrics}
We report two groups of metrics: trajectory metrics, which measure the quality of the reconstructed 3D trajectory, and event metrics, which measure the quality of the detected bounces and racket hits.

\paragraph{Trajectory metrics.}
Because metric 3D annotation is scarce, prior monocular work reports accuracy mainly as 2D reprojection error, which is only weakly sensitive to displacement along the viewing ray. We follow that convention and additionally decompose the 3D error along and across the ray, so that the weakly observable direction is reported on its own. Let $\vect{e}_i=\hat{\vect{p}}_i-\vect{p}_i$ denote the position error at frame $i$, and let $\vect{d}_i=(\vect{p}_i-\vect{C}_c)/\|\vect{p}_i-\vect{C}_c\|_2$ be the unit viewing ray from the camera center $\vect{C}_c$ to the \emph{ground-truth} ball position. We then report the following four per-frame errors, the first three in metric 3D and the last in the image plane:
\begin{itemize}
    \item \textbf{Position error (Pos)} is the Euclidean position error $\|\vect{e}_i\|_2$ in meters.
    \item \textbf{Along-ray error (Depth)} is the absolute error component along the viewing ray, $|\vect{e}_i^\top\vect{d}_i|$, the weakly observable direction under a monocular view.
    \item \textbf{Transverse error (Perp)} is the magnitude of the component across the ray, $\|\vect{e}_i-(\vect{e}_i^\top\vect{d}_i)\vect{d}_i\|_2$. The three are related per frame by $\mathrm{Pos}^2=\mathrm{Depth}^2+\mathrm{Perp}^2$.
    \item \textbf{Reprojection error (Reproj)} is the image-plane distance $\|\Pi(\hat{\vect{p}}_i)-\vect{u}_i^{\mathrm{px}}\|_2$ in pixels between the predicted position projected by the evaluation camera and the observed 2D pixel location $\vect{u}_i^{\mathrm{px}}=(X_i,Y_i)^\top$ (the detector track on real footage, the projected ground truth on synthetic data); frames whose prediction falls behind the camera are excluded.
\end{itemize}
All trajectory errors are reported as means pooled over all valid frames of the split.

\paragraph{Event metrics.}
We report event quality as \textbf{bounce F1 score (Bounce F1)} and \textbf{hit F1 score (Hit F1)}. Each detected event time is paired with at most one annotated contact, and each annotated contact with at most one detection. Scanning the rally in chronological order, we pair a detection with the nearest annotated contact of the same type whenever the two lie within 50\,ms of each other. A pair is a true positive; a detection left unpaired is a false positive; an annotated contact left unpaired is a false negative. We accumulate these counts over all rallies of the split and compute one F1 from the totals, rather than averaging per-rally scores.

\subsection{Comparison with State of the Art}
\label{sec:exp-sota}
Table~\ref{tab:main-comparison} reports the comparison, which supports two observations.

\begin{table}[t]
\centering
{\small
\begin{tabular}{@{}lcccc@{}}
\toprule
& Pos & Depth & Perp & Reproj \\
Method & (m)\,$\downarrow$ & (m)\,$\downarrow$ & (m)\,$\downarrow$ & (px)\,$\downarrow$ \\
\midrule
\multicolumn{5}{@{}l}{\textit{Synthetic tennis dataset}} \\
SynthNet$^{\ddagger}$ & --- & 2.227 & 0.003 & 0.4 \\
Uplifting & \second{0.146} & \textbf{0.132} & \second{0.034} & \second{3.6} \\
TT4D & 0.239 & 0.208 & 0.084 & 9.0 \\
TT3D (oracle bounce)$^{\dagger}$ & 0.899 & 0.896 & 0.022 & 2.2 \\
\textbf{PhysLift (ours)} & \textbf{0.137} & \second{0.135} & \textbf{0.013} & \textbf{1.3} \\
\midrule
\multicolumn{5}{@{}l}{\textit{Real tennis dataset}} \\
SynthNet$^{\ddagger}$ & --- & 2.700 & 0.018 & 2.0 \\
Uplifting & \second{0.675} & 0.666 & \second{0.054} & \second{5.9} \\
TT4D & 0.686 & \second{0.659} & 0.112 & 11.9 \\
TT3D (oracle bounce)$^{\dagger}$ & 1.073 & 1.068 & 0.047 & 4.7 \\
\textbf{PhysLift (ours)} & \textbf{0.641} & \textbf{0.638} & \textbf{0.031} & \textbf{2.8} \\
\bottomrule
\end{tabular}
}
\caption{Comparison on the synthetic and real tennis datasets. $^{\dagger}$~TT3D uses ground-truth bounce times and event-local windows. $^{\ddagger}$~SynthNet minimizes reprojection error per flight segment. Among the whole-trajectory methods (Uplifting, TT4D, and PhysLift), bold and \second{underline} mark the best and second-best values.}
\label{tab:main-comparison}
\end{table}

PhysLift addresses the complementary limitations of reprojection fitting and pure lifting. Although SynthNet achieves low Perp and Reproj errors, its image-space objective leaves depth underconstrained, producing Depth errors of 2.227\,m on the synthetic dataset and 2.700\,m on the real dataset. By anchoring flight segments at detected bounces, PhysLift reduces these errors to 0.135\,m and 0.638\,m, respectively, with less than 1\,px additional reprojection error. TT3D's remaining Depth errors of approximately 0.9\,m to 1.1\,m show that bounce anchoring alone is insufficient without a learned depth prior. PhysLift also outperforms both Uplifting and TT4D on the real dataset, achieving lower Depth, Perp, and Reproj errors of 0.638\,m, 0.031\,m, and 2.8\,px, respectively.

Overall, event-aware refinement improves image-space consistency while preserving metric depth accuracy, preventing the reconstructed trajectory from drifting along the viewing ray.

\subsection{Ablation: Refinement Mechanism}
\label{sec:exp-ablate-ode}
To isolate the contribution of event conditioning, we compare ETR with geometric ODE fitting (Appendix~\ref{app:geom-ode}). Both methods use the same lifting backbone and gravity-and-drag model. The geometric baseline detects events from the raw 3D track and uses no ground anchors. Table~\ref{tab:abl-ode} reports the results.

\begin{table}[t]
\centering
{\small
\begin{tabular}{@{}lcccc@{}}
\toprule
& Pos & Depth & Perp & Reproj \\
Refinement & (m)\,$\downarrow$ & (m)\,$\downarrow$ & (m)\,$\downarrow$ & (px)\,$\downarrow$ \\
\midrule
\multicolumn{5}{@{}l}{\textit{Synthetic tennis dataset}} \\
none (raw backbone) & 0.146 & \second{0.132} & \second{0.034} & \second{3.6} \\
geometric ODE fitting & \second{0.142} & \textbf{0.129} & 0.038 & 4.0 \\
\textbf{ETR (ours)} & \textbf{0.137} & 0.135 & \textbf{0.013} & \textbf{1.3} \\
\midrule
\multicolumn{5}{@{}l}{\textit{Real tennis dataset}} \\
none (raw backbone) & \second{0.675} & 0.666 & \second{0.054} & \second{5.9} \\
geometric ODE fitting & 0.681 & \second{0.662} & 0.082 & 8.4 \\
\textbf{ETR (ours)} & \textbf{0.641} & \textbf{0.638} & \textbf{0.031} & \textbf{2.8} \\
\bottomrule
\end{tabular}
}
\caption{Refinement mechanism, all rows on the same Uplifting backbone. Geometric ODE fitting applies the same flight model without predicted events, ground anchors, or guards. Bold marks the best value in each column and \second{underline} the second best.}
\label{tab:abl-ode}
\end{table}

On RTT, geometric ODE fitting increases transverse error from 0.054\,m to 0.082\,m and reprojection error from 5.9\,px to 8.4\,px. Errors in contact timing can shift the fit because it lacks ground anchors. On STT, geometric fitting slightly reduces position and depth errors but increases transverse and reprojection errors. ETR improves all four metrics on RTT. On STT, its along-ray error increases by 0.003\,m, while its transverse error falls from 0.034\,m to 0.013\,m and its overall position error falls from 0.146\,m to 0.137\,m.

\subsection{Ablation: Event Source}
\label{sec:exp-ablate-events}
We compare BHNet with geometric event detection on the trajectories predicted by Uplifting and TT4D. Table~\ref{tab:event-f1} reports detection accuracy. Appendix~\ref{sec:exp-ablate-event-etr} measures how changing the event source affects reconstruction under a fixed ETR configuration.

\begin{table}[t]
\centering
{\small
\begin{tabular}{@{}llcc@{}}
\toprule
Split & Event source & Bounce F1 $\uparrow$ & Hit F1 $\uparrow$ \\
\midrule
Synth & Geometric (Uplifting) & 0.987 & \second{0.960} \\
Synth & Geometric (TT4D) & \second{0.993} & 0.685 \\
Synth & BHNet (ours) & \textbf{0.996} & \textbf{0.963} \\
\midrule
Real & Geometric (Uplifting) & 0.953 & \second{0.726} \\
Real & Geometric (TT4D) & \second{0.972} & 0.586 \\
Real & BHNet (ours) & \textbf{0.977} & \textbf{0.892} \\
\bottomrule
\end{tabular}
}
\caption{Event detection quality at a 50\,ms matching tolerance, with bold marking the best value per split and \second{underline} the second best. Geometric events are strong for bounces but produce many spurious hits (80 false positives for TT4D on real versus 5 for BHNet); BHNet's advantage is concentrated in hit detection and cross-domain stability.}
\label{tab:event-f1}
\end{table}

Geometric bounce detection is already reliable, so the bounce-F1 gap is small, although BHNet still leads on both splits (0.977/0.996 against 0.972/0.993 for the best geometric variant). BHNet's decisive advantage is hit detection, where it reaches 0.892 F1 on real data against 0.726/0.586 for the geometric alternatives, with an order of magnitude fewer false positives. It also degrades less across domains (hit F1 drops by 0.071 from the synthetic to the real split, versus 0.234 for Uplifting-based geometric detection), because it does not rely on clean extrema of the raw 3D track.

\section{Conclusion}

We present PhysLift, a framework that reconstructs 3D tennis ball trajectories from monocular video using detected tennis events and flight physics. Two components carry the method. BHNet detects the bounces and racket hits that delimit free-flight intervals. ETR then refines the trajectory segment by segment, balancing the detected events, the raw predicted trajectory, the 2D reprojection error, and a gravity-and-drag flight model.

We also release two datasets: RTT, the first public tennis dataset with per-frame 3D ball ground truth, and STT, a simulated dataset of 30{,}000 rallies whose physics is calibrated to RTT. On both, PhysLift attains state-of-the-art accuracy, with 0.641\,m and 0.137\,m mean position error respectively.

\section*{Acknowledgments}
We thank our colleagues at Shenzhen Cedarobo Technology Co., Ltd. for their assistance with real-world data collection and for helping coordinate computing resources for this work. We also thank the anonymous reviewers for their constructive feedback.

\setlength{\bibhang}{1em}
\setlength{\bibsep}{.55em plus 3pt minus 1pt}
\renewcommand{\bibfont}{\interlinepenalty=10000}
\bibliography{references}

\twocolumn[
\begin{center}
    {\LARGE\bf Technical Appendix\par}
    \vskip 1.2em
\end{center}
]

\noindent In the Appendix, we provide the following:
\begin{itemize}
    \setlength{\itemsep}{0pt}
    \setlength{\parskip}{0pt}
    \setlength{\parsep}{0pt}
    \item Appendix~\ref{app:method-figs}: supplementary details and visualizations
    of the court coordinate system and BHNet.
    \item Appendix~\ref{app:etr-details}: implementation details and physical
    scope of ETR.
    \item Appendix~\ref{app:extra-abl}: additional experiments, including ETR
    component, coverage, event-source, and temporal-baseline ablations,
    along-ray depth parameterization, and general video-depth/4D comparisons.
    \item Appendix~\ref{app:realgt}: the RTT capture rig and ground-truth
    reconstruction procedure.
    \item Appendix~\ref{app:stt-details}: the STT dataset generation protocol.
    \item Appendix~\ref{app:geom-ode}: the geometric ODE fitting baseline.
    \item Appendix~\ref{app:impl}: implementation and training details.
\end{itemize}

\appendix
\setcounter{figure}{0}
\setcounter{table}{0}
\setcounter{algorithm}{0}
\setcounter{equation}{0}
\renewcommand{\thefigure}{\thesection\arabic{figure}}
\renewcommand{\thetable}{\thesection\arabic{table}}
\renewcommand{\thealgorithm}{\thesection\arabic{algorithm}}
\renewcommand{\theequation}{\thesection\arabic{equation}}
\makeatletter
\@addtoreset{figure}{section}
\@addtoreset{table}{section}
\@addtoreset{algorithm}{section}
\@addtoreset{equation}{section}
\makeatother

\section{Supplementary Details and Visualizations of the Court Coordinate System and BHNet}
\label{app:method-figs}

The main paper defines the court-fixed coordinate system and its use in
calibration in Sections~\ref{sec:problem} and~\ref{sec:preprocessing}, and
introduces the BHNet outputs and supervision in
Section~\ref{sec:architecture}. This appendix adds two visualizations that make
the calibration geometry and BHNet's architecture-to-segmentation pipeline
explicit.

\begin{figure}[b]
    \centering
    \includegraphics[width=0.94\linewidth]{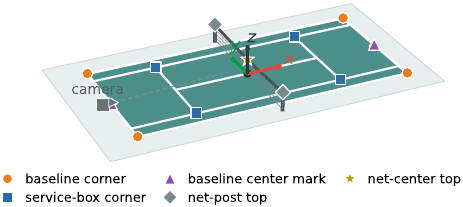}
    \caption{Court-fixed coordinate frame and 13 landmarks used for monocular camera calibration.}
    \label{fig:court}
\end{figure}

Figure~\ref{fig:court} consolidates the court-fixed frame and the 13 landmarks
used for monocular calibration. The origin lies at the court center on the
playing surface; the $+x$-axis points along the court length away from the
camera-side baseline, the $+z$-axis points upward, and the $+y$-axis completes
the right-handed frame. The landmarks comprise four baseline corners, four
service-box corners, two baseline center marks, two net-post tops, and the
net-center top. The camera glyph marks the monocular input side, and the
vertical scale is enlarged for clarity.

Figure~\ref{fig:bhnet} shows how BHNet forms the event-delimited flight segments
used by ETR. The upper diagram contains separate heads for bounces and racket
hits. Both receive the shared lifting feature through a stop-gradient. Each
predicts a confidence score and a time-to-event value.

\begingroup
\captionsetup{type=figure}
\centering
\begin{subfigure}{\columnwidth}
    \centering
    \includegraphics[width=0.733\linewidth]{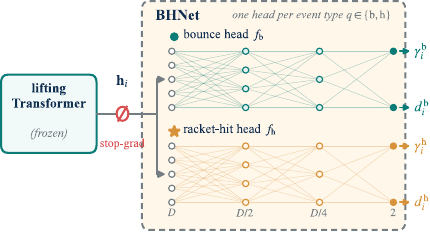}\\[1pt]
    {\small\textbf{Top:} Event-head architecture.}
\end{subfigure}
\par
\begin{subfigure}{\columnwidth}
    \centering
    \includegraphics[width=0.85\linewidth]{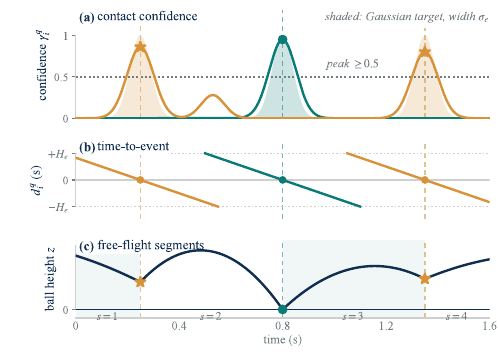}\\[1pt]
    {\small\textbf{Bottom:} Supervision targets and decoding pipeline.}
\end{subfigure}
\caption{BHNet event heads: architecture (top) and supervision/decoding pipeline (bottom).}
\label{fig:bhnet}
\par\endgroup

The lower diagram is read
from top to bottom along a shared time axis. Blue marks bounces, orange marks
racket hits, and vertical guides align the same contacts across rows. Row~(a)
compares the confidence traces with their Gaussian targets. Local peaks above
the dashed threshold are retained as candidate contacts. Row~(b) shows the
auxiliary target $d_i^{q*}=\tau_i^{q,\mathrm{near}}-t_i$ within the supervision
window $\pm H_e$. Its value is positive before a contact, zero at the contact,
and negative afterward. Each diagonal covers one local contact window. Row~(c)
places the decoded contacts on the ball-height trajectory. The blue marker is a
court bounce, whereas the orange markers are racket hits that may occur above
the court. Together with the first and last visible frames, these contacts
divide the trajectory into four consecutive free-flight segments
$s=1,\ldots,4$ for ETR (Algorithm~\ref{alg:segmentation}). Thus, row~(a)
provides the candidate contacts, and row~(c) shows the resulting segmentation.
Row~(b) provides temporal supervision during training but does not determine
the segment boundaries.

Together, Figures~\ref{fig:court} and~\ref{fig:bhnet} clarify two structures in
the reconstruction pipeline: the court-fixed frame anchors monocular geometry,
and BHNet provides the events that delimit ETR flight segments.

\section{ETR Implementation Details}
\label{app:etr-details}

This appendix complements the ETR formulation in Section~\ref{sec:decoder}
with implementation details.

Throughout this appendix, what we call an operator is a normalized residual
vector constructed from the optimization variables and used in the
least-squares objective.

Because the residual operators below repeatedly stack vector-valued terms and
use one-sided penalties, we restate two notational conventions used throughout
this appendix. Following the main text, $\operatorname{col}$ stacks its
arguments into one vector, and $[a]_+=\max(a,0)$ denotes the positive part of
$a$.

\subsection{Event Decoding and Segment Initialization}

Algorithm~\ref{alg:segmentation} decodes BHNet logits into retained
confidence-tagged events and event-delimited flight segments. It then
initializes their states from the visible-frame observations, raw network
trajectory, and camera calibration.

At a retained bounce boundary, the knot position is initialized by intersecting the camera ray through its observed pixel $(u_{\mathrm{b}}^{\mathrm{px}},v_{\mathrm{b}}^{\mathrm{px}})$ with the ball-center contact plane:
\begin{equation}
    \begin{aligned}
        \vect{r}_{\mathrm{b}}^{\,0}
        &=\vect{C}_c+
        \frac{z_{\mathrm{ball}}-C_{c,z}}{d_z}\vect{d},\\
        \vect{C}_c&=-\vect{R}_c^\top\vect{t}_c,\\
        \vect{d}&=\vect{R}_c^\top\vect{K}^{-1}
        [u_{\mathrm{b}}^{\mathrm{px}},
        v_{\mathrm{b}}^{\mathrm{px}},1]^\top .
    \end{aligned}
    \label{eq:anchor}
\end{equation}
Here $\vect{C}_c$ is the camera center in world coordinates and $\vect{d}$ the ray direction; $z_{\mathrm{ball}}$ is the ball-center contact height rather than the ground plane $z=0$.

\begin{algorithm}[tb]
    \caption{Event decoding and segment initialization for ETR.}
    \label{alg:segmentation}
    \small
    \begin{algorithmic}[1]
        \Require timestamps $\{t_i\}_{i=1}^{T}$, visible-frame index set $\mathcal{V}$, observed pixels $\{\vect{u}_i^{\mathrm{px}}\}_{i\in\mathcal{V}}$
        \Require raw positions $\{\hat{\vect{p}}^{\,\mathrm{net}}_i\}_{i=1}^{T}$, event logits $\{(\ell_i^{\mathrm{b}},\ell_i^{\mathrm{h}})\}_{i=1}^{T}$, camera $(\vect{K},\vect{R}_c,\vect{t}_c)$
        \Ensure retained bounce/hit frame-index sets $\mathcal{E}_{\mathrm{b}},\mathcal{E}_{\mathrm{h}}$ and associated confidences
        \Ensure $S$ flight segments with boundaries $\{\tau_s\}_{s=1}^{S+1}$ and initial states $\{\vect{y}_s^0\}_{s=1}^{S}$
        \Statex \textbf{Decode and reconcile event candidates}
        \For{$q\in\{\mathrm{b},\mathrm{h}\}$}
            \State $\gamma_i^q\gets\operatorname{sigmoid}(\ell_i^q)$ for every $i\in\mathcal{V}$
            \State $\mathcal{C}_q\gets$ temporal local maxima with $\gamma_i^q\ge0.5$
            \State $\mathcal{E}_q\gets$ greedy NMS of $\mathcal{C}_q$ by decreasing $\gamma_i^q$ \Comment{gap $\ge3$ frames}
        \EndFor
        \State $\mathcal{E}_{\mathrm{h}}\gets\{i\in\mathcal{E}_{\mathrm{h}}:\gamma_i^{\mathrm{h}}\ge0.60,\ i\notin\mathcal{E}_{\mathrm{b}}\}$ \Comment{bounce priority}
        \Statex \textbf{Form event-delimited segments}
        \State $\tau_{\mathrm{first}}\gets\min_{i\in\mathcal{V}}t_i$; $\tau_{\mathrm{last}}\gets\max_{i\in\mathcal{V}}t_i$
        \State $\mathcal{T}_{\mathrm{E}}\gets\operatorname{sort}\{t_i:i\in\mathcal{E}_{\mathrm{b}}\cup\mathcal{E}_{\mathrm{h}},\ \tau_{\mathrm{first}}<t_i<\tau_{\mathrm{last}}\}$
        \State $S\gets|\mathcal{T}_{\mathrm{E}}|+1$
        \State $(\tau_1,\ldots,\tau_{S+1})\gets(\tau_{\mathrm{first}},\mathcal{T}_{\mathrm{E}},\tau_{\mathrm{last}})$
        \State assign $[\tau_s,\tau_{s+1})$ to segment $s$; include $\tau_{S+1}$ in segment $S$
        \Statex \textbf{Initialize boundary knots}
        \For{$s=1$ \textbf{to} $S+1$}
            \State $i_s^{\mathrm{near}}\gets\arg\min_{i\in\{1,\ldots,T\}}|t_i-\tau_s|$
            \If{$i_s^{\mathrm{near}}\in\mathcal{E}_{\mathrm{b}}$}
                \State $\vect{r}_s^0\gets$ ray--contact-plane intersection from $\vect{u}_{i_s^{\mathrm{near}}}^{\mathrm{px}}$ (Eq.~\ref{eq:anchor})
            \Else
                \State $\mathcal{W}_s\gets\{j\in\{1,\ldots,T\}:|j-i_s^{\mathrm{near}}|\le2\}$
                \State $\vect{r}_s^0\gets\operatorname*{median}_{j\in\mathcal{W}_s}\hat{\vect{p}}_j^{\,\mathrm{net}}$ \Comment{componentwise}
            \EndIf
        \EndFor
        \Statex \textbf{Initialize segment states (gravity-only)}
        \State $g_0\gets\SI{9.81}{\meter\per\second\squared}$
        \For{$s=1$ \textbf{to} $S$}
            \State $\Delta t_s\gets\max(\tau_{s+1}-\tau_s,\SI{0.01}{\second})$; $\Delta\vect{r}_s\gets\vect{r}_{s+1}^0-\vect{r}_s^0$
            \State $\vect{v}_{s,xy}^0\gets\Delta\vect{r}_{s,xy}/\Delta t_s$; $v_{s,z}^0\gets(\Delta r_{s,z}+\tfrac{1}{2}g_0\Delta t_s^2)/\Delta t_s$
            \State $\vect{y}_s^0\gets[(\vect{r}_s^0)^\top,(\vect{v}_s^0)^\top]^\top$
        \EndFor
    \end{algorithmic}
\end{algorithm}

It is worth mentioning that the ray--plane intersection initializes but does
not constrain a bounce knot; its contact height enters optimization through
the soft ground residual in Eq.~\ref{eq:contact-operator}.

\subsection{Observation and Contact Operators}

\paragraph{Observation operator.}
The purpose of the observation operator is to keep the optimized trajectory's
reprojection close to the observed 2D track while preventing its along-ray
depth from deviating excessively from that of the raw network trajectory. To
this end, it combines pixel reprojection with an along-ray prior.

Here $\vect{u}_i^{\mathrm{px}}$ denotes the observed 2D ball position in pixel
coordinates. The observation operator produces the following residual vector:
\begin{equation}
    \begin{aligned}
        \vect{\rho}_{\mathrm{obs}}
        &=\operatorname{col}_{i\in\mathcal{V}}\left(
        \frac{\Pi(\vect{r}(t_i))-\vect{u}_i^{\mathrm{px}}}
        {\sigma_{\mathrm{px}}},
        e_i^{\mathrm{ray}}\right),\\
        \lambda_i(\vect{p})
        &=\langle\vect{p}-\vect{C}_c,\vect{d}_i^{\mathrm{net}}\rangle,\\
        e_i^{\mathrm{ray}}
        &=\frac{
        \lambda_i(\vect{r}(t_i))
        -\lambda_i(\hat{\vect{p}}^{\,\mathrm{net}}_i)}
        {\sigma_{\mathrm{depth},s(i)}},\\
        \vect{d}_i^{\mathrm{net}}
        &=\frac{\hat{\vect{p}}^{\,\mathrm{net}}_i-\vect{C}_c}
        {\|\hat{\vect{p}}^{\,\mathrm{net}}_i-\vect{C}_c\|_2}.
    \end{aligned}
    \label{eq:depth-prior}
\end{equation}
Here $\vect{d}_i^{\mathrm{net}}$ points from the camera center to the network prediction $\hat{\vect{p}}^{\,\mathrm{net}}_i$ (Eq.~\ref{eq:position-head}), and $\lambda_i$ gives the corresponding along-ray coordinate. Reprojection aligns the rollout with the observed pixels, while $e_i^{\mathrm{ray}}$ anchors only its weakly observed depth coordinate to the network prediction.

The two normalization scales, $\sigma_{\mathrm{px}}$ and
$\sigma_{\mathrm{depth},s}$, in Eq.~\ref{eq:depth-prior} are set differently.
The pixel scale $\sigma_{\mathrm{px}}$ is fixed at $3$ pixels. The purpose of
adapting the depth scale $\sigma_{\mathrm{depth},s}$ is to reduce the weight of
the along-ray prior for segments whose raw trajectories have large median 2D
reprojection errors. Since $\sigma_{\mathrm{depth},s}$ normalizes
$e_i^{\mathrm{ray}}$ in Eq.~\ref{eq:depth-prior}, a larger value weakens this
prior. We therefore increase $\sigma_{\mathrm{depth},s}$ with the segment-wise
median 2D reprojection error. For segment $s$, let $r_s^{\mathrm{px}}$ be the
median 2D reprojection error of the raw network trajectory over its visible
frames. We define
\begin{equation}
    \begin{aligned}
        \eta_s
        &=\min\left\{1,
        \max\left[0,\frac{r_s^{\mathrm{px}}-12}{12}\right]
        \right\},\\
        \sigma_{\mathrm{depth},s}
        &=(0.30+1.20\eta_s)\,\si{\meter}.
    \end{aligned}
    \label{eq:adaptive-depth}
\end{equation}
Under this schedule, $\sigma_{\mathrm{depth},s}$ equals \SI{0.30}{\meter} when
$r_s^{\mathrm{px}}\leq 12$ pixels, grows linearly to \SI{1.50}{\meter} as
$r_s^{\mathrm{px}}$ reaches $24$ pixels, and remains saturated thereafter.

\paragraph{Contact operator.}
The purpose of the contact operator is to maintain position continuity between
adjacent flight segments while imposing bounce-specific physics at retained
interior bounces. To this end, it combines boundary position continuity with
bounce contact and velocity-change constraints.

Here $\mathcal{S}_{\mathrm{b}}^{\circ}\subseteq\{2,\ldots,S\}$ indexes the
starts of segments following retained interior bounces. We write
$\vect{v}_s^{-}=\vect{v}_{s-1}(\tau_s)$ and
$\vect{v}_s^{+}=\vect{v}_s$ for the velocities immediately before and after
boundary $s$. The contact operator produces the following residual vector:
\begin{equation}
    \begin{aligned}
        \vect{\rho}_{\mathrm{contact}}
        &=\operatorname{col}\Bigg(
        \left\{\frac{\vect{r}_{s-1}(\tau_s)-\vect{r}_s}
        {\sigma_{\mathrm{cont}}}\right\}_{s=2}^{S},
        \left\{\vect{b}_s\right\}_{s\in\mathcal{S}_{\mathrm{b}}^{\circ}}
        \Bigg),\\
        \vect{b}_s
        &=\begin{bmatrix}
        \dfrac{r_{s,z}-z_{\mathrm{ball}}}{\sigma_{\mathrm{g}}(\gamma_s^{\mathrm{b}})}
        \\[1mm]
        \dfrac{w_s^{\mathrm{b}}(\vect{v}_{s,xy}^{+}-\vect{v}_{s,xy}^{-})}
        {\sigma_{xy}}
        \\[1mm]
        \dfrac{w_s^{\mathrm{b}}(v_{s,z}^{+}+e_zv_{s,z}^{-})}
        {\sigma_z}
        \end{bmatrix},
        \quad s\in\mathcal{S}_{\mathrm{b}}^{\circ}.
    \end{aligned}
    \label{eq:contact-operator}
\end{equation}
The first block enforces position continuity at every interior boundary. For a retained bounce, the three entries of $\vect{b}_s$ respectively impose ball-center contact height, horizontal-velocity preservation, and vertical-velocity reversal with restitution. In contrast, a hit contributes only continuity because a racket stroke may change velocity discontinuously.

In Eq.~\ref{eq:contact-operator}, the position-continuity term is normalized by
$\sigma_{\mathrm{cont}}=\SI{0.06}{\meter}$. The first entry of $\vect{b}_s$,
which measures the ball-center contact-height error, uses
$z_{\mathrm{ball}}=\SI{0.033}{\meter}$. Its scale
$\sigma_{\mathrm{g}}(\gamma_s^{\mathrm{b}})$ is determined by bounce
confidence as follows:
\begin{equation}
    \sigma_{\mathrm{g}}(\gamma)=
    \begin{cases}
        \SI{0.02}{\meter}, & \gamma>0.9,\\
        \SI{0.03}{\meter}, & 0.7<\gamma\leq0.9,\\
        \SI{0.05}{\meter}, & \gamma\leq0.7.
    \end{cases}
    \label{eq:bounce-ground-scale}
\end{equation}
In Eq.~\ref{eq:contact-operator}, the second and third entries of $\vect{b}_s$
are the horizontal- and vertical-velocity terms, respectively. Both are
weighted by
$w_s^{\mathrm{b}}=\sqrt{\max(\gamma_s^{\mathrm{b}},0.1)}$. The horizontal
term is normalized by $\sigma_{xy}=\SI{1.0}{\meter\per\second}$, whereas the
vertical term uses restitution $e_z=0.80$ and is normalized by
$\sigma_z=\SI{4.0}{\meter\per\second}$. Lower confidence can therefore enlarge
the contact-height scale and reduce the shared velocity weight, weakening the
bounce-specific residuals while leaving position continuity unchanged.

\subsection{Validity Operator and Drag Prior}

The purpose of the validity operator is to penalize physically implausible
trajectories while regularizing the shared drag coefficient. Unlike the
observation and contact operators, it contains no measurement terms. To this
end, it combines one-sided penalties on flight samples, segment speeds,
segment starts, and hit heights with a Gaussian drag prior.

For clarity, $\vect{r}_s(t)=(r_{s,x}(t),r_{s,y}(t),r_{s,z}(t))^\top$ denotes
the 3D position at time $t$ in segment $s$. When the time argument is omitted,
$\vect{r}_s=(r_{s,x},r_{s,y},r_{s,z})^\top$ denotes the position at the
segment start time $\tau_s$.

Each one-sided physical constraint in the first four blocks below has the form
$[g(\vect{x})]_+/\sigma$, where $g(\vect{x})\leq0$ means that the constraint
is satisfied. For example, the flight-height coordinate of
$\vect{\rho}_{\mathrm{flight}}$ uses
$g(\vect{x})=\SI{0.033}{\meter}-r_{s,z}(t)$ and
$\sigma=\SI{0.05}{\meter}$. Thus, only constraint violations contribute
nonzero residuals. The final block instead encodes the Gaussian drag prior.
Stacking these five blocks gives the validity operator:
\begin{equation}
    \begin{aligned}
        \vect{\rho}_{\mathrm{valid}}
        &=\operatorname{col}\Bigl(
        \vect{\rho}_{\mathrm{flight}},
        \vect{\rho}_{\mathrm{speed}},
        \vect{\rho}_{\mathrm{start}},\\[-1mm]
        &\hspace{5.7em}
        \vect{\rho}_{\mathrm{hit}},
        \rho_{\mathrm{drag}}\Bigr).
    \end{aligned}
    \label{eq:validity-operator}
\end{equation}

\paragraph{Flight support.}
The first block in Eq.~\ref{eq:validity-operator},
$\vect{\rho}_{\mathrm{flight}}$, applies at every visible rollout sample and
segment endpoint. It concatenates the height violation
$[\SI{0.033}{\meter}-r_{s,z}(t)]_+/\SI{0.05}{\meter}$ and the court-length
extent violation
$[|r_{s,x}(t)|-\SI{16.5}{\meter}]_+/\SI{1.0}{\meter}$.

\paragraph{Segment-start and hit support.}
The second block in Eq.~\ref{eq:validity-operator},
$\vect{\rho}_{\mathrm{speed}}$, concatenates
$[\|\vect{v}_s\|_2-\SI{60}{\meter\per\second}]_+
/\SI{2}{\meter\per\second}$ over $s=1,\ldots,S$. Let
$\mathcal{S}_{\mathrm{h}}$ index retained hit starts. Because bounce boundaries
take priority, $\mathcal{S}_{\mathrm{nb}}=\{1\}\cup\mathcal{S}_{\mathrm{h}}$
indexes all non-bounce starts. The third block is
$\vect{\rho}_{\mathrm{start}}
=\operatorname{col}_{s\in\mathcal{S}_{\mathrm{nb}}}
\vect{\rho}_{s}^{\mathrm{start}}$, where
\begin{equation}
    \vect{\rho}_{s}^{\mathrm{start}}
    =w_s^{\mathrm{h}}\operatorname{col}\!\left(
    \begin{aligned}
        &\frac{[|r_{s,x}|-\SI{13.5}{\meter}]_+}{\SI{0.5}{\meter}},
        \frac{[|r_{s,y}|-\SI{6.0}{\meter}]_+}{\SI{0.5}{\meter}},\\
        &\frac{[\SI{0.05}{\meter}-r_{s,z}]_+
        +[r_{s,z}-\SI{8}{\meter}]_+}{\SI{0.2}{\meter}}
    \end{aligned}
    \right).
    \label{eq:etr-start-support}
\end{equation}
At a retained hit,
$w_s^{\mathrm{h}}=\sqrt{\max(\gamma_s^{\mathrm{h}},0.1)}$; the first segment
start uses $w_s^{\mathrm{h}}=1$. The fourth block,
$\vect{\rho}_{\mathrm{hit}}$, concatenates over
$s\in\mathcal{S}_{\mathrm{h}}$ the stroke-height violations
$[\SI{0.35}{\meter}-r_{s,z}]_+/\SI{0.01}{\meter}$ and
$[r_{s,z}-\SI{3.0}{\meter}]_+/\SI{0.30}{\meter}$.

\paragraph{Drag prior.}
The final block in Eq.~\ref{eq:validity-operator} is the scalar drag prior
$\rho_{\mathrm{drag}}=(k_d-k_d^0)/\sigma_{k_d}$. It uses
$k_d^0=\SI{0.021}{\per\meter}$ and
$\sigma_{k_d}=\SI{0.005}{\per\meter}$, and $k_d$ is initialized at $k_d^0$.
The optimizer may propose any value of $k_d$. Before integrating the trajectory
to compute the residuals, the proposed value is limited to
$[0.012,0.035]\,\si{\per\meter}$. Together, the
five blocks in Eq.~\ref{eq:validity-operator} enter ETR through
$\|\vect{\rho}_{\mathrm{valid}}(\vect{x})\|_2^2$ in
Eq.~\ref{eq:refinement-objective}.

\paragraph{Physical scope and omitted effects.}
Omitting the Magnus force in ETR does not imply that spin is physically
negligible. STT simulates spin-dependent Magnus dynamics
(Appendix~\ref{app:stt-details}), so the learned lifting prior is trained on
spin-affected trajectories. However, monocular 2D tracks only weakly constrain
spin rate, and incorporating estimated spin into Magnus-based refinement
degraded trajectory accuracy in our experiments. ETR therefore adopts a reduced
gravity--drag flight model to avoid integrating systematic errors from poorly
constrained spin estimates. In addition, ETR models free-flight segments
delimited by court bounces and racket hits; collisions with the net or players
require dedicated contact models and lie outside the currently validated scope.

\subsection{Applicability Guards}
\label{app:etr-guards}

The purpose of the applicability guards is to require a metric ground anchor
and prevent the optimized trajectory from deviating excessively from the raw
network trajectory. To this end, a pre-fit
guard checks for a retained interior bounce, while a post-fit guard checks the
median along-ray change introduced by optimization.

Let $\mathcal{E}_{\mathrm{b}}^{\circ}$ denote the retained interior bounces.
When $\mathcal{E}_{\mathrm{b}}^{\circ}=\varnothing$, the pre-fit guard returns
the raw network trajectory because no metric ground anchor is available. If
this guard passes, ETR performs the optimization. The resulting trajectory,
evaluated at the input timestamps, is denoted
$\hat{\vect{p}}^{\,\mathrm{ETR}}_{1:T}$. To decide whether to accept this
candidate, the post-fit guard measures its median along-ray difference from
the raw network trajectory:
\begin{equation}
    \Delta_{\mathrm{ray}}
    =\operatorname*{median}_{i\in\mathcal{V}}
    \left|
    \lambda_i(\hat{\vect{p}}^{\,\mathrm{ETR}}_i)
    -\lambda_i(\hat{\vect{p}}^{\,\mathrm{net}}_i)
    \right|,
    \label{eq:delta-ray}
\end{equation}
Here $\lambda_i$ is defined in Eq.~\ref{eq:depth-prior}, and
$\delta_{\mathrm{ray}}$ is the post-fit acceptance threshold. The two guards
then select
\begin{equation}
    \hat{\vect{p}}_{1:T}
    =
    \begin{cases}
        \hat{\vect{p}}^{\,\mathrm{ETR}}_{1:T},
        & \mathcal{E}_{\mathrm{b}}^{\circ}\neq\varnothing
        \ \text{and}\ \Delta_{\mathrm{ray}}\le\delta_{\mathrm{ray}},\\
        \hat{\vect{p}}^{\,\mathrm{net}}_{1:T},
        & \text{otherwise},
    \end{cases}
    \label{eq:etr-output}
\end{equation}
with $\delta_{\mathrm{ray}}=\SI{1}{\meter}$ in every experiment. Empirical
acceptance and fallback rates for both guards across the real and synthetic
splits are reported in Appendix~\ref{sec:exp-ablate-etr-comp}
(Table~\ref{tab:etr-coverage}); all fallback segments remain in the reported
metrics.

\paragraph{Runtime.}
On one thread of an AMD EPYC 7763 CPU, the complete ETR optimization takes
\SI{2.05}{\second} per multi-rally trajectory on average.

\section{Additional Experiments}
\label{app:extra-abl}

Sections~\ref{sec:architecture} and~\ref{sec:decoder} present BHNet and ETR in
their final configurations and state the main design choices used in our
experiments. This appendix provides supporting evidence through: (1)~a
sensitivity analysis of the principal ETR residual scales; (2)~ETR component
ablations, guard acceptance statistics, paired bootstrap uncertainty, and
downstream physical errors; (3)~a controlled comparison of event sources under
fixed ETR; (4)~BHNet training, supervision, and temporal-detection baseline
comparisons; (5)~an alternative along-ray depth parameterization (RayCourt);
and (6)~comparisons with general-purpose video depth and 4D tracking methods.

All dataset construction details, the geometric ODE fitting baseline, and the
implementation and training configurations used in these experiments are
documented in Appendices~\ref{app:realgt}--\ref{app:stt-details},
\ref{app:geom-ode}, and~\ref{app:impl}, respectively.

\subsection{Sensitivity to Principal ETR Residual Scales}
\label{sec:exp-ablate-refine}

Table~\ref{tab:abl-refine} reports a sensitivity analysis of the three
principal scales that balance image alignment, depth anchoring, and
cross-segment continuity: $\sigma_{\mathrm{px}}$, the base
$\sigma_{\mathrm{depth}}$, and $\sigma_{\mathrm{cont}}$. Starting from P-full,
the reference configuration used in all other ETR experiments, we perturb one
scale at a time over a broad range. P-full sets $\sigma_{\mathrm{px}}=3$, a
base $\sigma_{\mathrm{depth}}=\SI{0.30}{\meter}$ for the adaptive rule, and
$\sigma_{\mathrm{cont}}=\SI{0.06}{\meter}$, while keeping the shared drag
variable free under the prior $0.021\pm0.005$\,\si{\per\meter}
(Appendix~\ref{app:etr-details}).

\begin{table}[!htb]
\centering
\small
\setlength{\tabcolsep}{4pt}
\begin{tabular}{@{}lcccc@{}}
\toprule
& Pos & Depth & Perp & Reproj \\
Configuration & (m)\,$\downarrow$ & (m)\,$\downarrow$ & (m)\,$\downarrow$ & (px)\,$\downarrow$ \\
\midrule
\multicolumn{5}{@{}l}{\textit{Synthetic tennis dataset}} \\
\textbf{P-full (reference)} & 0.137 & 0.135 & 0.013 & 1.3 \\
\quad $\sigma_{\mathrm{px}}=1$ & 0.172 & 0.170 & 0.012 & 1.3 \\
\quad $\sigma_{\mathrm{px}}=8$ & 0.131 & 0.126 & 0.016 & 1.7 \\
\quad $\sigma_{\mathrm{depth}}=0.15$ m & 0.130 & 0.126 & 0.014 & 1.5 \\
\quad $\sigma_{\mathrm{depth}}=1.00$ m & 0.178 & 0.176 & 0.013 & 1.4 \\
\quad $\sigma_{\mathrm{cont}}=0.02$ m & 0.137 & 0.133 & 0.015 & 1.6 \\
\quad $\sigma_{\mathrm{cont}}=0.20$ m & 0.131 & 0.129 & 0.013 & 1.4 \\
\midrule
\multicolumn{5}{@{}l}{\textit{Real tennis dataset}} \\
\textbf{P-full (reference)} & 0.641 & 0.638 & 0.031 & 2.8 \\
\quad $\sigma_{\mathrm{px}}=1$ & 0.651 & 0.648 & 0.025 & 2.5 \\
\quad $\sigma_{\mathrm{px}}=8$ & 0.651 & 0.647 & 0.034 & 3.5 \\
\quad $\sigma_{\mathrm{depth}}=0.15$ m & 0.652 & 0.648 & 0.028 & 2.9 \\
\quad $\sigma_{\mathrm{depth}}=1.00$ m & 0.648 & 0.645 & 0.026 & 2.6 \\
\quad $\sigma_{\mathrm{cont}}=0.02$ m & 0.640 & 0.637 & 0.031 & 3.2 \\
\quad $\sigma_{\mathrm{cont}}=0.20$ m & 0.649 & 0.647 & 0.026 & 2.7 \\
\bottomrule
\end{tabular}
\caption{Sensitivity analysis of the principal ETR residual scales.}
\label{tab:abl-refine}
\end{table}

The sweep exposes the expected trade-off between image agreement and depth anchoring. Reducing $\sigma_{\mathrm{px}}$ from 3 to 1 lowers real-split Perp from \SI{0.031}{\meter} to \SI{0.025}{\meter} and Reproj from 2.8 to 2.5 pixels, but raises synthetic Depth from \SI{0.135}{\meter} to \SI{0.170}{\meter}. Increasing the base $\sigma_{\mathrm{depth}}$ to \SI{1.00}{\meter} weakens the depth prior and raises synthetic Depth to \SI{0.176}{\meter}. Varying $\sigma_{\mathrm{cont}}$ from \SI{0.02}{\meter} to \SI{0.20}{\meter} changes Pos by at most \SI{0.006}{\meter} on synthetic data and \SI{0.008}{\meter} on real data. Overall, the three residual scales affect different error components, and no single setting consistently improves all metrics across both datasets.

\subsection{ETR Component Ablation, Coverage, and Uncertainty}
\label{sec:exp-ablate-etr-comp}

\paragraph{Component ablation.}
Because the main comparison in Table~\ref{tab:abl-ode} replaces the entire ETR
pipeline with geometric ODE fitting, we further isolate three individual ETR
mechanisms: bounce ground anchoring, the learned along-ray depth prior, and the
applicability guards. Starting from the full ETR configuration (reported in
Table~\ref{tab:main-comparison}), we disable one mechanism at a time while
holding the network predictions, event detections, and remaining ETR settings
fixed. Table~\ref{tab:abl-etr-components} summarizes the results on both
evaluation splits.

\begin{table}[!htb]
\centering
\small
\setlength{\tabcolsep}{4pt}
\begin{tabular}{@{}lcccc@{}}
\toprule
& Pos & Depth & Perp & Reproj \\
Configuration & (m)\,$\downarrow$ & (m)\,$\downarrow$ & (m)\,$\downarrow$ & (px)\,$\downarrow$ \\
\midrule
\multicolumn{5}{@{}l}{\textit{Synthetic tennis dataset}} \\
\textbf{Full ETR (Table~\ref{tab:main-comparison})} & 0.137 & 0.135 & 0.013 & 1.3 \\
\quad w/o bounce anchor & 0.135 & 0.132 & 0.013 & 1.4 \\
\quad w/o depth prior & 0.379 & 0.375 & 0.017 & 1.9 \\
\quad w/o guards & 0.134 & 0.131 & 0.013 & 1.4 \\
\midrule
\multicolumn{5}{@{}l}{\textit{Real tennis dataset}} \\
\textbf{Full ETR (Table~\ref{tab:main-comparison})} & 0.641 & 0.638 & 0.031 & 2.8 \\
\quad w/o bounce anchor & 0.696 & 0.693 & 0.028 & 2.8 \\
\quad w/o depth prior & 0.868 & 0.864 & 0.030 & 3.2 \\
\quad w/o guards & 0.687 & 0.683 & 0.028 & 2.9 \\
\bottomrule
\end{tabular}
\caption{Single-component ablation of ETR. Full ETR matches
Table~\ref{tab:main-comparison}; each remaining row removes one mechanism from
the refinement pipeline.}
\label{tab:abl-etr-components}
\end{table}

Removing the along-ray depth prior causes the largest degradation on both
splits, raising Pos from \SI{0.641}{\meter} to \SI{0.868}{\meter} on real data
and from \SI{0.137}{\meter} to \SI{0.379}{\meter} on synthetic data; without a
learned depth prior, the optimizer drifts along the weakly observable viewing
ray. Removing the bounce anchor or applicability guards causes slight
differences on synthetic rallies, where raw lifting errors are already small,
but degrades real-data Pos to \SI{0.696}{\meter} and \SI{0.687}{\meter},
respectively, confirming their value under real-world noise and domain shift.

\paragraph{Applicability guard coverage.}
Table~\ref{tab:etr-coverage} reports how frequently ETR passes both
applicability guards (Appendix~\ref{app:etr-guards}) versus falling back to the
raw lifting trajectory. ETR is accepted on 54/56 real segments (96.43\%) and
298/300 synthetic segments (99.33\%), for an overall acceptance rate of 98.88\%.
On real data, one fallback is triggered by the absence of a retained interior
bounce and one by an excessive median along-ray shift
($\Delta_{\mathrm{ray}}>\SI{1}{\meter}$); on synthetic data, both fallbacks
occur due to lacking a usable interior bounce. All segments, including
fallbacks, are retained in the denominator of every metric reported in the
paper.

\begin{table}[!htb]
\centering
\small
\setlength{\tabcolsep}{2.5pt}
\begin{tabular}{@{}lccccc@{}}
\toprule
& & Accepted & Fallback & No bounce & Depth shift \\
Split & Segs & (\%) & (\%) & (\%) & (\%) \\
\midrule
Real & 56 & 54 (96.43) & 2 (3.57) & 1 (1.79) & 1 (1.79) \\
Synth & 300 & 298 (99.33) & 2 (0.67) & 2 (0.67) & 0 (0.00) \\
\midrule
Total & 356 & 352 (98.88) & 4 (1.12) & 3 (0.84) & 1 (0.28) \\
\bottomrule
\end{tabular}
\caption{ETR applicability-guard acceptance and fallback rates. Fallback
segments keep the raw lifting output and remain included in all reported
metrics.}
\label{tab:etr-coverage}
\end{table}

\paragraph{Paired bootstrap uncertainty and synthetic depth trade-off.}
To quantify the statistical uncertainty of ETR's real-data gains over the raw
lifting backbone, we perform 2{,}000 paired rally-segment bootstrap resamples
over the 56 real segments. ETR lowers real Pos by a mean of
\SI{3.40}{\centi\meter} (95\% CI $[\SI{1.88}{}, \SI{4.99}{}]\,\si{\centi\meter}$)
and real Depth by \SI{2.82}{\centi\meter} (95\% CI
$[\SI{1.30}{}, \SI{4.40}{}]\,\si{\centi\meter}$), with both confidence intervals
strictly excluding zero. These intervals characterize sampling uncertainty in
the mean reduction across rally segments rather than per-rally predictive
intervals; the current model does not output per-rally predictive variance. On
synthetic rallies, where raw lifting Depth is already low
(\SI{0.132}{\meter}), ETR balances depth anchoring against image consistency
and physical constraints: Depth increases slightly by \SI{3}{\milli\meter} (to
\SI{0.135}{\meter}), while Perp drops by 62\% (\SI{0.034}{} to
\SI{0.013}{\meter}) and Reproj by 64\% (3.6 to 1.3\,px), reducing overall Pos
from \SI{0.146}{\meter} to \SI{0.137}{\meter}.

\paragraph{Downstream landing and speed accuracy.}
Because bounce anchoring directly constrains the 3D position at court contact,
PhysLift's landing accuracy is substantially tighter than its
trajectory-averaged Pos error: mean landing $xy$ error is
\SI{14.6}{\centi\meter} on real and \SI{6.4}{\centi\meter} on synthetic rallies
(median \SI{8.9}{\centi\meter} and \SI{4.9}{\centi\meter}), and ball speed MAE
is \SI{1.61}{\meter\per\second} on real and \SI{0.57}{\meter\per\second} on
synthetic rallies. Achieving millimeter-level precision required for automated
line calling remains an open direction for future work.

\subsection{Controlled Comparison of Event Sources under Fixed ETR}
\label{sec:exp-ablate-event-etr}

Table~\ref{tab:event-f1} evaluates event detection quality in isolation, whereas
Table~\ref{tab:abl-ode} varies both the event source and the refinement
formulation. To isolate how event quality affects final 3D reconstruction, we
fix the released lifting checkpoint, cached raw trajectories, ETR objective,
dynamics, optimization budget (bounce-required crops, minimum crop length 20,
sequence length 250, $\mathrm{max\_nfev}=300$), and applicability guards, and
replace only the bounce/hit event source among: (i)~geometric event detection
from raw 3D extrema (Appendix~\ref{app:geom-ode}), (ii)~BHNet predictions, and
(iii)~ground-truth event timestamps (\textbf{GT oracle}). The GT oracle
supplies event times only and never exposes 3D ground-truth positions to the
optimizer. All variants run with zero solver failures and keep all fallback
segments in the evaluation denominator. Because this controlled study uses its
own frozen ablation protocol (giving synthetic BHNet Depth \SI{0.131}{\meter}
versus \SI{0.135}{\meter} in Table~\ref{tab:main-comparison}), all paired
differences are computed strictly within this controlled comparison.

\begin{table}[!htb]
\centering
\small
\setlength{\tabcolsep}{3.2pt}
\begin{tabular}{@{}lccccc@{}}
\toprule
& Pos & Depth & Perp & Reproj & D-P95 \\
Event source & (m)\,$\downarrow$ & (m)\,$\downarrow$ & (m)\,$\downarrow$ & (px)\,$\downarrow$ & (m)\,$\downarrow$ \\
\midrule
\multicolumn{6}{@{}l}{\textit{Real tennis dataset (56 segments)}} \\
Geometry & 0.670 & 0.662 & 0.041 & 4.16 & 1.300 \\
\textbf{BHNet (ours)} & 0.641 & 0.638 & 0.027 & 2.80 & 1.299 \\
GT oracle & 0.626 & 0.623 & 0.026 & 2.74 & 1.277 \\
\midrule
\multicolumn{6}{@{}l}{\textit{Synthetic tennis dataset (300 segments)}} \\
Geometry & 0.134 & 0.131 & 0.014 & 1.46 & 0.325 \\
\textbf{BHNet (ours)} & 0.134 & 0.131 & 0.013 & 1.45 & 0.325 \\
GT oracle & 0.129 & 0.126 & 0.013 & 1.36 & 0.318 \\
\bottomrule
\end{tabular}
\caption{Controlled comparison of event sources under identical raw lifting
outputs, ETR objective, budget, and guards. D-P95 denotes the 95th percentile
of segment-level Depth error. GT oracle provides only event timestamps.}
\label{tab:abl-event-source-etr}
\end{table}

\begin{table}[!htb]
\centering
\small
\setlength{\tabcolsep}{3pt}
\begin{tabular}{@{}lcc@{}}
\toprule
Metric & Geom $\to$ BHNet [95\% CI] & BHNet $\to$ GT [95\% CI] \\
\midrule
\multicolumn{3}{@{}l}{\textit{Real tennis dataset}} \\
Pos (cm) & 2.84 [0.31, 6.10] & 1.49 [0.26, 2.99] \\
Depth (cm) & 2.33 [0.29, 4.81] & 1.47 [0.24, 2.97] \\
Perp (cm) & 1.38 [0.05, 3.50] & 0.13 [$-0.05$, 0.34] \\
Reproj (px) & 1.35 [0.11, 3.39] & 0.06 [$-0.12$, 0.27] \\
\midrule
\multicolumn{3}{@{}l}{\textit{Synthetic tennis dataset}} \\
Pos (cm) & 0.07 [$-0.08$, 0.23] & 0.49 [0.33, 0.67] \\
Depth (cm) & 0.07 [$-0.08$, 0.22] & 0.47 [0.30, 0.66] \\
Perp (cm) & 0.00 [$-0.02$, 0.03] & 0.09 [0.06, 0.12] \\
Reproj (px) & 0.00 [$-0.03$, 0.03] & 0.09 [0.07, 0.12] \\
\bottomrule
\end{tabular}
\caption{Paired error reductions (positive = improvement) and 95\% CIs from
2{,}000 segment-level bootstrap resamples computed on unrounded errors within
Table~\ref{tab:abl-event-source-etr}.}
\label{tab:abl-event-source-ci}
\end{table}

Tables~\ref{tab:abl-event-source-etr} and~\ref{tab:abl-event-source-ci} show
that on real data, replacing geometric events with BHNet under identical ETR
reduces Pos by \SI{2.84}{\centi\meter}, Depth by \SI{2.33}{\centi\meter}, Perp
by \SI{1.38}{\centi\meter}, and Reproj by 1.35\,px, with all four 95\% CIs
strictly excluding zero. Replacing BHNet with GT timestamps yields a further
\SI{1.49}{\centi\meter} Pos and \SI{1.47}{\centi\meter} Depth gain, while the
additional Perp and Reproj CIs cross zero. On synthetic data, geometric
detection is already strong on clean raw tracks (Table~\ref{tab:event-f1}), so
Geometry and BHNet are statistically indistinguishable (all four CIs cross
zero), whereas GT timestamps yield small but consistent improvements across all
four metrics. Note that GT oracle isolates only event-timing error rather than
giving a theoretical lower bound on 3D accuracy, as lifting-prior, 2D-tracking,
dynamics, and optimization errors remain; moreover, because real hit labels use
heuristic manual refinement, synthetic data provides the cleaner oracle
reference.

\subsection{BHNet Optimization, Supervision, and Temporal Detection Baselines}
\label{sec:exp-ablate-train}

Table~\ref{tab:abl-bhnet} evaluates two BHNet design choices on the real tennis
dataset. The upper block compares three optimization schemes using event F1 and
raw-network trajectory errors before ETR: \textbf{Joint single-stage} jointly
optimizes the lifting network and BHNet with event gradients. \textbf{Read-only
joint} trains them concurrently but blocks event gradients at the lifting
features using the stop-gradient of Eq.~\ref{eq:event-head}. \textbf{Two-stage
(ours)} first trains the lifting network and then freezes it while training
BHNet.

The lower block compares three supervision targets with a fixed lifting
network. It reports event F1 and post-ETR trajectory errors: \textbf{H0} uses a
one-hot heatmap, \textbf{H1} replaces it with a Gaussian heatmap, and \textbf{H2}
further adds TTE supervision.

\begin{table}[!htb]
\centering
\small
\setlength{\tabcolsep}{3pt}
\begin{tabular}{@{}lcccccc@{}}
\toprule
& B-F1 & H-F1 & Pos & Depth & Perp & Reproj \\
Variant & $\uparrow$ & $\uparrow$ & (m)\,$\downarrow$ & (m)\,$\downarrow$ & (m)\,$\downarrow$ & (px)\,$\downarrow$ \\
\midrule
\multicolumn{7}{@{}l}{\textit{Training scheme (raw network, before ETR)}} \\
\textbf{Two-stage (ours)} & \textbf{0.977} & \textbf{0.892} & \textbf{0.675} & \textbf{0.666} & \textbf{0.054} & \textbf{5.9} \\
Joint single-stage & 0.940 & \second{0.836} & \second{0.766} & \second{0.754} & \second{0.076} & 8.3 \\
Read-only joint & \second{0.957} & 0.815 & 0.797 & 0.784 & 0.077 & \second{8.2} \\
\midrule
\multicolumn{7}{@{}l}{\textit{Head supervision (after ETR)}} \\
H0 (one-hot) & 0.905 & 0.784 & 0.912 & 0.885 & 0.112 & 11.7 \\
H1 (+ Gaussian) & \second{0.947} & \second{0.862} & \second{0.744} & \second{0.736} & \second{0.048} & \second{4.6} \\
\textbf{H2 (+ TTE, ours)} & \textbf{0.977} & \textbf{0.892} & \textbf{0.641} & \textbf{0.638} & \textbf{0.031} & \textbf{2.8} \\
\bottomrule
\end{tabular}
\caption{Ablations of BHNet optimization and supervision on the real tennis
dataset. B-F1 and H-F1 denote bounce and hit F1, respectively.}
\label{tab:abl-bhnet}
\end{table}

For the optimization scheme, Two-stage performs best on every upper-block
metric. B-F1 and H-F1 reach 0.977 and 0.892, while Pos and Reproj decrease to
\SI{0.675}{\meter} and 5.9 pixels. Read-only joint remains below Two-stage even
though it blocks event gradients from the lifting network. Thus, stop-gradient
alone does not reproduce the benefit of separating the two training stages.

For target supervision, replacing the one-hot target with the Gaussian heatmap
provides the larger improvement. From H0 to H1, B-F1 rises from 0.905 to 0.947,
H-F1 rises from 0.784 to 0.862, and Pos decreases from \SI{0.912}{\meter} to
\SI{0.744}{\meter}. Adding TTE in H2 further raises B-F1 and H-F1 to 0.977 and
0.892 and lowers Pos to \SI{0.641}{\meter}. Overall, the aligned improvements in event F1 and trajectory errors show that
stronger event supervision also benefits ETR.

\paragraph{TTE-only full-sequence supervision.}
In H2, TTE is applied as an auxiliary dense supervision target within a local
$\pm\SI{0.30}{\second}$ neighborhood of each contact, while event decoding uses
only the Gaussian heatmap peaks. To verify whether TTE alone suffices without
Gaussian heatmap supervision, we trained a separate \textbf{TTE-only} head with
supervision over the full sequence. On the real split, TTE-only reaches only
0.676 Bounce F1 and 0.503 Hit F1, substantially below Gaussian-only (H1:
0.947/0.862) and Gaussian+TTE (H2: 0.977/0.892). This confirms that TTE is
ineffective as a standalone event detector, whereas combining it with Gaussian
targets supplies complementary directional temporal supervision that sharpens
heatmap localization for both event types.

\paragraph{Comparison with temporal localization and change-point baselines.}
To situate BHNet relative to broader temporal event detection methods, we
compare against two supervised temporal action localization architectures---the
boundary-sensitive temporal evaluation module \textbf{BSN-TEM}~\citep{lin2018bsn}
and a point-adapted \textbf{ActionFormer-point}~\citep{zhang2022actionformer}---as
well as two classical unsupervised change-point detectors,
\textbf{BOCPD}~\citep{adams2007bocpd} and \textbf{PELT}~\citep{killick2012pelt}.
BHNet, BSN-TEM, and ActionFormer-point receive the exact same input features
and STT training split, and all methods are evaluated at the same
\SI{50}{\milli\second} matching tolerance. Table~\ref{tab:abl-temporal-baselines}
summarizes the results, using the Table~\ref{tab:event-f1} scores for BHNet.

\begin{table}[!htb]
\centering
\small
\setlength{\tabcolsep}{2.5pt}
\begin{tabular}{@{}lccccc@{}}
\toprule
& Head & \multicolumn{2}{c}{Real F1 $\uparrow$} & \multicolumn{2}{c}{Synth F1 $\uparrow$} \\
\cmidrule(lr){3-4}\cmidrule(lr){5-6}
Method & params & B-F1 & H-F1 & B-F1 & H-F1 \\
\midrule
BOCPD & --- & 0.178 & 0.289 & 0.379 & 0.587 \\
PELT & --- & 0.129 & 0.329 & 0.417 & 0.685 \\
ActionFormer-point & 563K & \textbf{0.989} & 0.825 & 0.877 & 0.876 \\
BSN-TEM & 297K & \second{0.978} & \second{0.871} & \second{0.989} & \textbf{0.975} \\
\textbf{BHNet (ours)} & \textbf{20.8K} & 0.977 & \textbf{0.892} & \textbf{0.996} & \second{0.963} \\
\bottomrule
\end{tabular}
\caption{Comparison of BHNet with temporal localization and change-point
detection baselines at \SI{50}{\milli\second} tolerance. Supervised methods
share identical inputs and STT training data; BHNet scores match
Table~\ref{tab:event-f1}.}
\label{tab:abl-temporal-baselines}
\end{table}

Unsupervised change-point detectors (BOCPD and PELT) perform poorly because
they lack contact-type semantics and cannot reliably separate noisy 2D tracking
jitter or smooth ballistic curvature from true bounces and hits. Among
supervised detectors, BHNet achieves the highest real Hit F1 (0.892) and
synthetic Bounce F1 (0.996), while remaining competitive on real Bounce F1
(0.977 vs.\ 0.989 for ActionFormer-point and 0.978 for BSN-TEM) and synthetic
Hit F1 (0.963 vs.\ 0.975 for BSN-TEM). Crucially, BHNet achieves this accuracy
with only \num{20.8}\,K head parameters, compared with \num{297}\,K for BSN-TEM
($14.3\times$) and \num{563}\,K for ActionFormer-point ($27.1\times$). We also
note that BHNet differs in task formulation from time-series anomaly detection:
bounces and racket hits are physically defined, recurring events of nominal
rally play predicted with supervised class-specific labels rather than
departures from normal patterns.

\subsection{Alternative Output Parameterization: Along-Ray Depth Prediction}
\label{sec:exp-ablate-raycourt}

Given calibrated camera parameters and a 2D ball detection, the viewing ray at
each frame is geometrically determined, leaving only a single scalar depth
unknown. Following ray-constrained formulations such as \emph{Where Is the
Ball}~\citep{whereistheball2025}, we tested a depth-only lifting variant
(\textbf{RayCourt}) that predicts a single scalar along-ray height/depth
coordinate per frame and analytically unprojects the 3D ball position onto the
observed camera ray. Table~\ref{tab:abl-raycourt} compares RayCourt with full
PhysLift on the real tennis dataset.

\begin{table}[!htb]
\centering
\small
\setlength{\tabcolsep}{4pt}
\begin{tabular}{@{}lcccc@{}}
\toprule
& Pos & Depth & Perp & Reproj \\
Parameterization & (m)\,$\downarrow$ & (m)\,$\downarrow$ & (m)\,$\downarrow$ & (px)\,$\downarrow$ \\
\midrule
RayCourt (depth-only) & 1.013 & 0.995 & 0.086 & 9.2 \\
\textbf{PhysLift (ours)} & \textbf{0.641} & \textbf{0.638} & \textbf{0.031} & \textbf{2.8} \\
\bottomrule
\end{tabular}
\caption{Comparison between along-ray depth-only parameterization (RayCourt)
and full 3D coordinate lifting with ETR (PhysLift) on the real tennis dataset.}
\label{tab:abl-raycourt}
\end{table}

Although restricting prediction to a scalar along the viewing ray reduces the
output dimension from three to one and guarantees exact reprojection under
noiseless observations, real 2D ball detections and camera calibrations contain
noise. Treating the observed ray as a hard constraint prevents the temporal
network from jointly denoising transverse localization errors across frames and
amplifies small height or depth residuals along long, grazing viewing rays.
Predicting unconstrained 3D coordinates preserves temporal modeling flexibility
in the lifting backbone, allowing ETR to explicitly balance 2D reprojection
against the learned depth prior and bounce anchors.

\subsection{Comparison with General-Purpose Video Depth and 4D Tracking Methods}
\label{sec:exp-ablate-general4d}

To test whether general-purpose monocular video depth or 4D point-tracking
foundation models can serve as 3D trajectory priors for tennis balls, we
evaluated three recent methods on real tennis rallies: \textbf{Video Depth
Anything}~\citep{chen2025videodepthanything},
\textbf{Any4D}~\citep{karhade2025any4d}, and
\textbf{SpatialTrackerV2}~\citep{xiao2025spatialtrackerv2}. For Video Depth
Anything and Any4D, we estimate dense scene depth / metric 4D geometry from the
monocular video and sample the predicted depth along the TrackNetV3~\citep{chen2023tracknetv3}
2D ball detections to back-project 3D ball coordinates. For SpatialTrackerV2,
we tested both native 3D point tracking initialized on the ball and an assisted
setup that feeds TrackNetV3 2D tracks as pixel queries for 3D depth
back-projection.

In all three cases, mean 3D position error exceeds \SI{2}{\meter} on real
tennis rallies, compared with \SI{0.641}{\meter} for PhysLift. While Video Depth Anything and Any4D recover globally coherent
court geometry, the depth values sampled on the tiny, fast-moving tennis ball
remain unstable or nearly static, effectively blending into the background
surface behind the ball. SpatialTrackerV2 struggles to track the small,
motion-blurred ball persistently; even when supplied with TrackNetV3 2D
trajectories for depth back-projection, the recovered 3D paths fail to exhibit
coherent ballistic trajectories. These failures reflect a domain mismatch:
general video depth and 4D tracking models are trained predominantly on
large-scale scenes and foreground objects rather than tiny, high-speed
projectiles occupying only a few pixels per frame, motivating our specialized
lifting and event-conditioned physical refinement pipeline.

Overall, these additional experiments show that ETR's depth prior, bounce
anchors, applicability guards, and BHNet event predictions each contribute
measurably on real rallies, that BHNet matches heavier temporal detectors with
a fraction of the parameters, and that full 3D lifting with event-conditioned
refinement outperforms both ray-constrained depth prediction and off-the-shelf
general-purpose 4D/depth models.

\section{Capture Rig and Ground-Truth Reconstruction}
\label{app:realgt}

Section~\ref{sec:exp-data} introduces RTT and summarizes how its 3D ground
truth is obtained from four synchronized cameras. This appendix provides the
corresponding details of the capture rig, camera calibration, 2D ball
tracking, and multi-view triangulation.

\begin{figure}[!htb]
    \centering
    \includegraphics[width=\columnwidth]{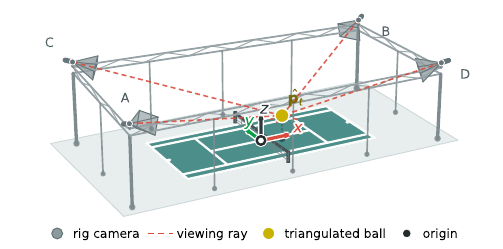}
    \caption{Capture-rig geometry at the measured camera positions in
    Table~\ref{tab:rig-extrinsics}. The four viewing rays are used to
    reconstruct the ball center $\hat{\vect{p}}_t$.}
    \label{fig:rig-geometry}
\end{figure}

\begin{figure}[!htb]
    \centering
    \begin{subfigure}[t]{0.487\columnwidth}
        \centering
        \includegraphics[width=\linewidth]{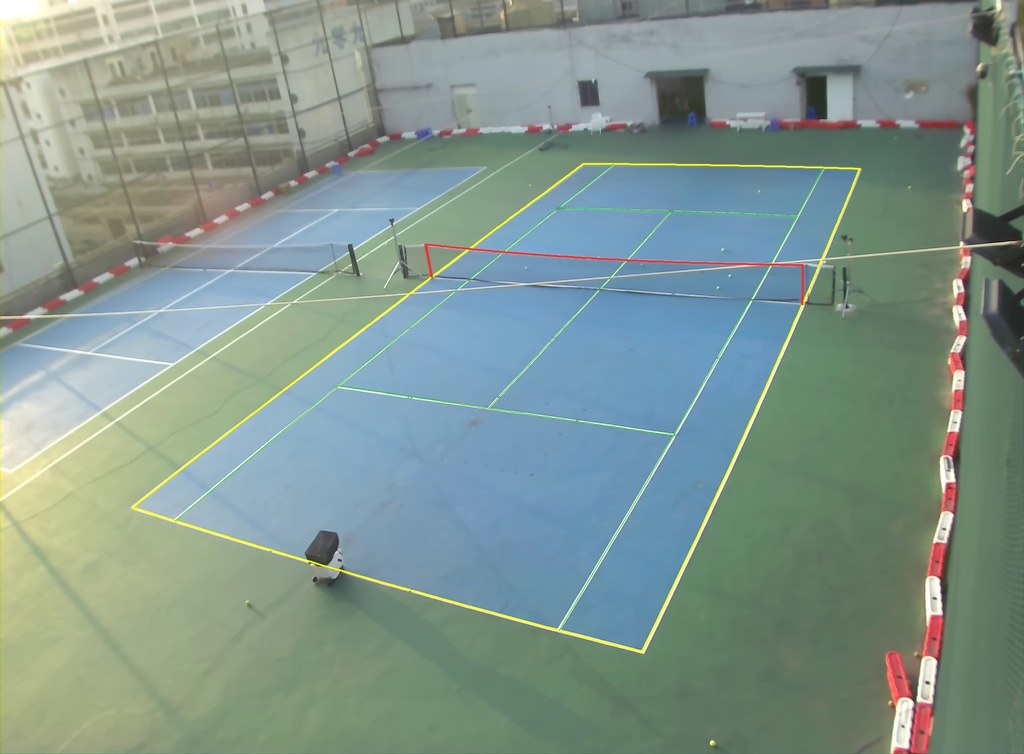}
        \caption{Camera A}
    \end{subfigure}\hfill
    \begin{subfigure}[t]{0.487\columnwidth}
        \centering
        \includegraphics[width=\linewidth]{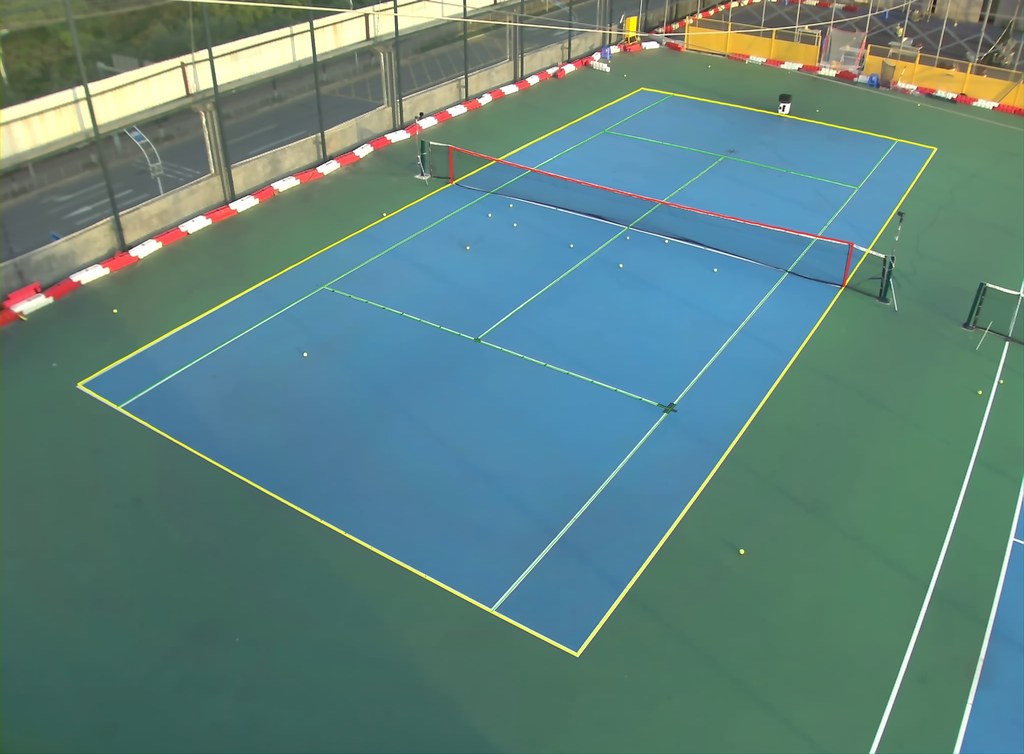}
        \caption{Camera B}
    \end{subfigure}

    \begin{subfigure}[t]{0.487\columnwidth}
        \centering
        \includegraphics[width=\linewidth]{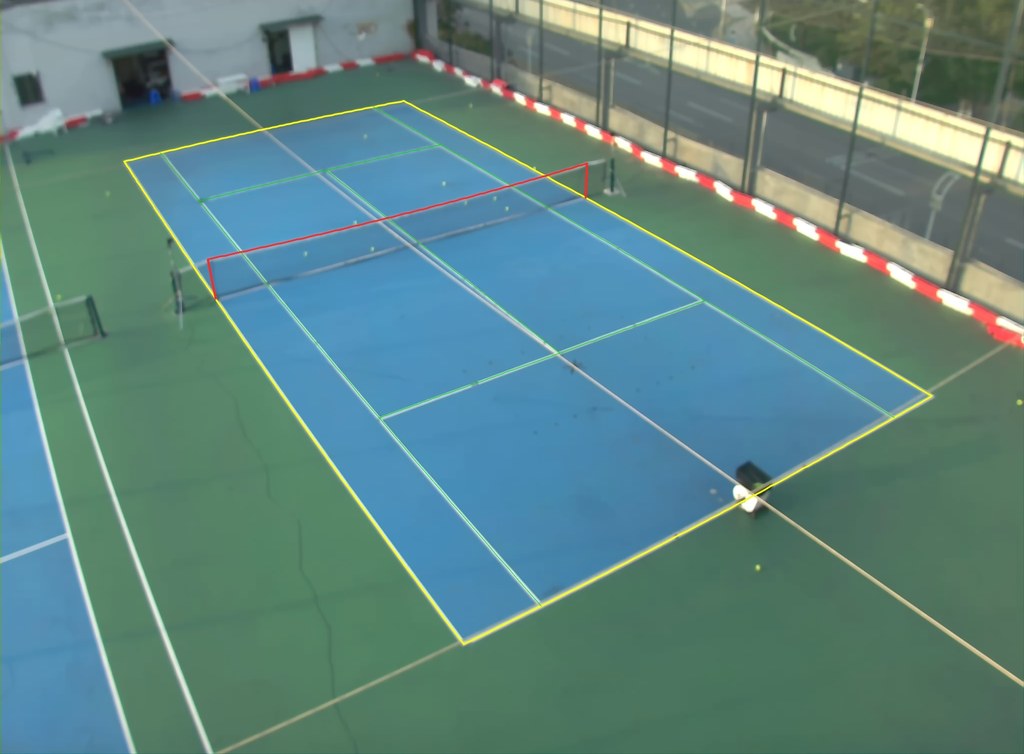}
        \caption{Camera C}
    \end{subfigure}\hfill
    \begin{subfigure}[t]{0.487\columnwidth}
        \centering
        \includegraphics[width=\linewidth]{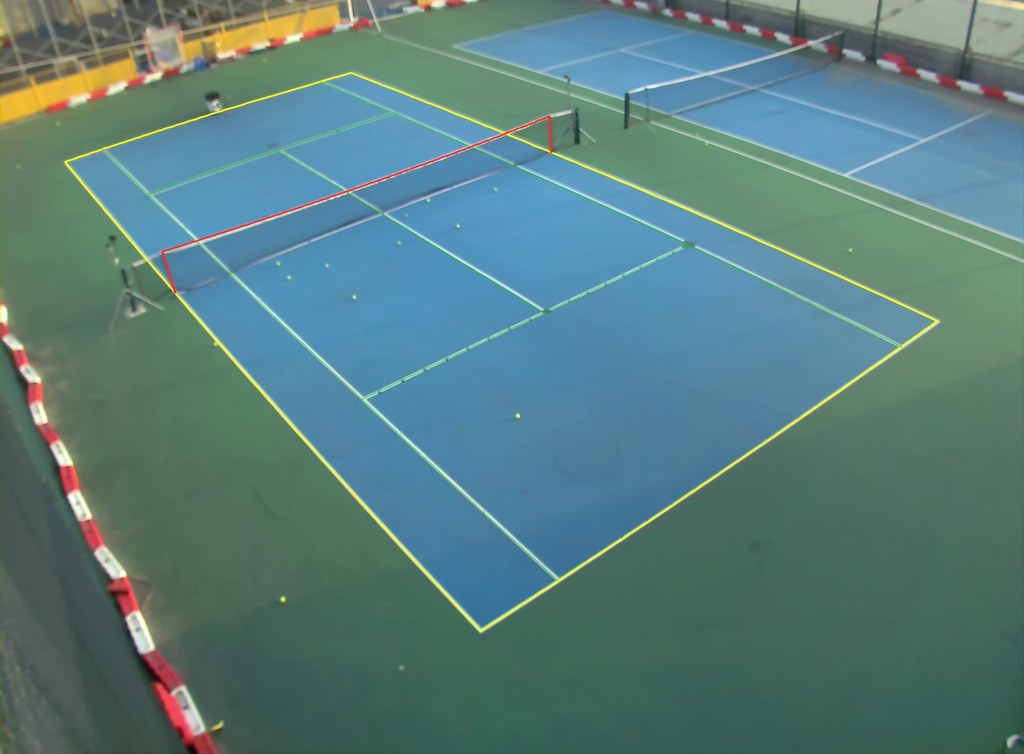}
        \caption{Camera D}
    \end{subfigure}
    \caption{Views from the four rig cameras: (a)~Camera A (SE), (b)~Camera B
    (NW), (c)~Camera C (SW), and (d)~Camera D (NE).}
    \label{fig:rig-views}
\end{figure}

\paragraph{Capture setup and coordinate frame.}
The rallies are recorded on a full-size indoor court surrounded by a frame
carrying one camera at each of its four corners. All four cameras stand outside
the playing area and face inward, providing overlapping coverage across the
complete court. Table~\ref{tab:rig-extrinsics} gives their positions in the
court-fixed frame defined in Fig.~\ref{fig:court}.
Figures~\ref{fig:rig-geometry}
and~\ref{fig:rig-views} show the capture geometry and the four camera views,
respectively.

\paragraph{Hardware and calibration.}
The four units are Chingmu R3 optical motion-capture cameras~\citep{chingmu2026r3}, hardware-synchronized to capture frames simultaneously at 50\,fps. The four cameras carry the same lens and calibrate to nearly the same intrinsics: focal lengths of \numrange{1748}{1751} pixels and a first radial distortion coefficient $k_1$ between $-0.198$ and $-0.164$. The cameras operate at a resolution of $2048\times1544$ pixels with a horizontal field of view of approximately \SI{60}{\degree}.

\paragraph{2D ball tracking.}
The ball is detected independently in each of the four synchronized views using TrackNetV3~\citep{chen2023tracknetv3}, the same detector used for the monocular input of Section~\ref{sec:preprocessing}. Because each rally contains a single ball and the cameras are synchronized, detections at the same frame index are treated as corresponding observations, so no cross-view matching is required.

\paragraph{Multi-view triangulation.}
Let $\bar{\vect{u}}_{j,t}$ be the undistorted homogeneous pixel observed by
camera $j$ at frame $t$, and let $(\vect{R}_j,\vect{t}_j)$ map world
coordinates to that camera. Its camera center, unit world-space ray direction,
and viewing ray are
\begin{equation}
\begin{aligned}
\vect{C}_j
  &= -\vect{R}_j^\top\vect{t}_j,\\
\vect{d}_{j,t}
  &= \frac{\vect{R}_j^\top\vect{K}_j^{-1}\bar{\vect{u}}_{j,t}}
  {\left\|\vect{R}_j^\top\vect{K}_j^{-1}
  \bar{\vect{u}}_{j,t}\right\|_2},\\
\vect{r}_{j,t}(\lambda)
  &= \vect{C}_j+\lambda\vect{d}_{j,t},\qquad \lambda\geq 0.
\end{aligned}
\label{eq:rig-rays}
\end{equation}
\begin{table}[t]
\centering
\small
\begin{tabular}{@{}lrrrc@{}}
\toprule
& \multicolumn{3}{c}{Position (\si{\meter})} & \\
\cmidrule(lr){2-4}
Camera & $x$ & $y$ & $z$ & Corner \\
\midrule
A & $-19.91$ & $-8.93$ & $9.39$ & SE \\
B & $18.20$ & $8.74$ & $8.97$ & NW \\
C & $-18.92$ & $9.11$ & $9.91$ & SW \\
D & $18.17$ & $-8.97$ & $9.27$ & NE \\
\bottomrule
\end{tabular}
\caption{Camera positions of the capture rig in the court-centered frame. The
$x$, $y$, and $z$ coordinates follow the court-length, court-width, and
vertical axes, respectively; the last column identifies the hall corner.}
\label{tab:rig-extrinsics}
\end{table}
The ball center is the point with the smallest total perpendicular distance to
the four rays:
\begin{equation}
\begin{aligned}
\vect{P}_{j,t}^{\perp}
  &= \vect{I}-\vect{d}_{j,t}\vect{d}_{j,t}^{\top},\\
\hat{\vect{p}}_t
  &= \arg\min_{\vect{p}}
  \sum_{j=1}^{4}
  \left\|\vect{P}_{j,t}^{\perp}
  (\vect{p}-\vect{C}_j)\right\|_2^2.
\end{aligned}
\label{eq:rig-triangulation}
\end{equation}
We solve this linear least-squares problem independently at each frame using
SVD. The four views remove the along-ray depth
ambiguity of a single view. Across the retained observations, the median
reprojection error is 1.95\,px (Section~\ref{sec:exp-data}).

\paragraph{Track filtering and segmentation.}
We retain only frames with detections in all four views and a reprojection
error of at most 5\,px. Frames must also have a median 3D speed of at least
\SI{3}{\meter\per\second} within a five-frame window. Tracks are split at gaps
longer than five frames. Segments shorter than \SI{0.3}{\second} are discarded,
and each retained segment is further divided into non-overlapping windows of
at most \SI{3.0}{\second}.

\section{STT Dataset Generation Details}
\label{app:stt-details}

Section~\ref{sec:exp-data} introduces STT and summarizes its RTT-calibrated
simulation and dataset composition. This appendix provides the complete
trajectory-generation and dataset-construction procedure.

\paragraph{RTT-based physical calibration.}
We estimate aerodynamic drag, spin, and bounce restitution from the RTT
trajectories. For each free-flight span between annotated bounces and racket
hits, nonlinear least squares jointly fits the initial position, initial
velocity, and drag coefficient $k_d$ to the observed 3D positions. The fitted
motion follows
$\dot{\vect{v}}=\vect{g}-k_d\|\vect{v}\|\vect{v}$ and is integrated using
fourth-order Runge--Kutta with a maximum step size of
\SI{10}{\milli\second}.

Across the RTT spans with drag-only RMS below \SI{0.20}{\meter}, the median is
$k_d=0.0212\,\si{\per\meter}$. The lateral-spin fits yield approximately 68\%
topspin, 24\% near-flat spin,
and 8\% backspin, with median and 90th-percentile angular speeds of 83 and
\SI{196}{\radian\per\second}. The normal restitution coefficient estimated
from RTT court bounces is approximately 0.78.
Together, these estimates define the aerodynamic, spin, and contact regimes
used to configure the STT simulator.

\paragraph{STT trajectory generation.}
Each STT rally is simulated in MuJoCo on a regulation tennis court
(\SI{23.77}{\meter} by \SI{10.97}{\meter}, with a \SI{0.914}{\meter}
center net) using a \SI{0.057}{\kilogram}, \SI{0.0335}{\meter}-radius ball.
The implicit integrator advances at \SI{1}{\milli\second}, the rally controller
checks events every \SI{2}{\milli\second}, and position, velocity, and angular
velocity are recorded at 100\,fps.

Table~\ref{tab:stt-physics} summarizes the physical parameters used by the STT
simulator.
\begin{table}[htbp]
  \centering
  \small
  \renewcommand{\arraystretch}{0.94}
  \begin{tabular}{@{}ll@{}}
    \toprule
    Parameter & Value \\
    \midrule
    Gravity $g_z$ & $-9.81\,\si{\meter\per\second\squared}$ \\
    Air density $\rho_a$ & \SI{1.2}{\kilogram\per\meter\cubed} \\
    Air viscosity $\mu_a$ & \SI{2e-5}{\pascal\second} \\
    Blunt-drag coefficient & 0.283 \\
    Slender-drag coefficient & 0.25 \\
    Angular-drag coefficient & 0.2 \\
    Kutta-lift coefficient & 1.0 \\
    Magnus-lift coefficient & 0.75 \\
    Quadratic-drag coefficient $k_d$ & $0.021\,\si{\per\meter}$ \\
    Spin-decay rate & $\approx15\%\,\si{\per\second}$ \\
    Normal restitution & 0.71--0.79 \\
    Tangential friction coefficient & 0.1 \\
    \bottomrule
  \end{tabular}
  \caption{Physical parameters used in STT trajectory generation.}
  \label{tab:stt-physics}
\end{table}

Table~\ref{tab:stt-stroke-sampling} summarizes the corresponding sampling
distributions. Here, the opening side is the court side from which a rally
begins, the feed is the first stroke, and returns are the subsequent strokes.
\begin{table}[!htbp]
  \centering
  \small
  \renewcommand{\arraystretch}{0.94}
  \begin{tabular}{@{}ll@{}}
    \toprule
    Sampled quantity & Distribution or value \\
    \midrule
    Rally-opening side & 0.5 per side \\
    Feed longitudinal coordinate & $\mathcal{U}(7,11)\,\si{\meter}$ \\
    Feed lateral coordinate & $\mathcal{U}(-4,4)\,\si{\meter}$ \\
    Feed height & $\mathcal{U}(1.0,3.5)\,\si{\meter}$ \\
    Target longitudinal coordinate & $\mathcal{U}(7,10.5)\,\si{\meter}$ \\
    Target lateral coordinate & $\mathcal{U}(-4,4)\,\si{\meter}$ \\
    Low target height & $\mathcal{U}(0.5,2.5)\,\si{\meter}$ \\
    Low-height probability & 0.72 \\
    High target height & $\mathcal{U}(2.5,6.5)\,\si{\meter}$ \\
    High-height probability & 0.28 \\
    Flight time & $\mathcal{U}(0.35,1.10)\,\si{\second}$ \\
    Slow-stroke probability & 0.11 \\
    Slow-stroke target coordinate & $\mathcal{U}(1.5,6.0)\,\si{\meter}$ \\
    Slow-stroke flight time & $\mathcal{U}(1.0,1.5)\,\si{\second}$ \\
    Topspin probability & 0.54 \\
    Near-flat-spin probability & 0.26 \\
    Backspin probability & 0.20 \\
    Topspin angular speed & $\mathcal{U}(10,140)\,\si{\radian\per\second}$ \\
    Near-flat angular speed & $\mathcal{U}(0,40)\,\si{\radian\per\second}$ \\
    Backspin angular speed & $\mathcal{U}(70,230)\,\si{\radian\per\second}$ \\
    \bottomrule
  \end{tabular}
  \caption{Sampling settings for STT feeds, returns, and spin.}
  \label{tab:stt-stroke-sampling}
\end{table}

Our basic strategy is to generate each stroke toward a sampled virtual target
$\vect{q}$. A virtual target is a sampled point used to initialize the outgoing
velocity rather than a required ball-contact location. Given the current
position $\vect{r}$ and sampled flight time
$\tau$, we initialize the outgoing velocity using the gravity-compensated
ballistic solution
\begin{equation}
    \vect{v}_0=\frac{\vect{q}-\vect{r}}{\tau}
    +[0,0,\tfrac{1}{2}g\tau]^\top,
\end{equation}
Without aerodynamic effects, this velocity would place the ball at $\vect{q}$
after $\tau$. Notably, this equation only initializes the outgoing velocity.
We initialize each stroke with this velocity, and MuJoCo then simulates the
trajectory under the full drag--Magnus dynamics.

The RTT statistics guide the spin sampler. Spin is resampled at the feed and
each return using the probabilities and angular-speed ranges in
Table~\ref{tab:stt-stroke-sampling}. Importantly, topspin and backspin are
defined relative to the ball's flight direction rather than fixed court axes.
We therefore set the nominal spin axis perpendicular to the outgoing horizontal
direction $\hat{\vect{v}}_h$. Specifically, topspin uses
$[-\hat v_{h,y},\hat v_{h,x},0]^\top$, backspin uses its negative, and
near-flat spin selects either direction with equal probability. Finally, we
perturb the nominal axis direction by a zero-mean Gaussian angle with a
standard deviation of \SI{15}{\degree} to introduce spin-axis variation.

\paragraph{Rally construction and filtering.}
We model racket returns as instantaneous state resets rather than mesh
contacts. After
a bounce on the receiver's side, a descending ball is returned when
$8.5\leq|x|\leq13.5\,\si{\meter}$ and
$0.35\leq z\leq1.6\,\si{\meter}$, followed by a
\SI{10}{\milli\second} cooldown.

Each rally contains an opening feed followed by 2--4 returns. A failed return
may be resampled up to 30 times, with at most 300 backtracks per rally; failure
means a net collision, out-of-bounds state, wrong-side bounce, or second bounce
before the next return. Simulation stops at the first terminal event after the
target number of returns or at \SI{12}{\second}. We retain rallies with at
least 30 frames, at least two bounces spanning both court sides, and peak
height at most \SI{7}{\meter}.

\paragraph{Camera sampling and projection.}
For each sampled rally window, we draw a broadcast-style pinhole camera at
$2560\times1440$ resolution. Distance is \SIrange{25}{60}{\meter}, azimuth lies
within \SI{10}{\degree} of the behind-baseline axis, and polar angle is
\SIrange{35}{82}{\degree} from vertical (elevation
\SIrange{8}{55}{\degree}). We draw $f_x/d\sim\mathcal{U}(80,135)$ and
$f_y/f_x\sim\mathcal{U}(0.95,1.05)$, place the principal point at the image
center, and aim within 15\% of the court length and width from its center at
height $\mathcal{U}(0.2,1.2)\,\si{\meter}$. The unnormalized camera-right
vector receives vertical perturbation
$\epsilon\sim\mathcal{U}(-0.1,0.1)$.

After sampling, we accept a view only when all ball and landmark points are at
least \SI{0.5}{\meter} in front of the camera, every ball point is in frame,
and the projected court spans more than 35\% of the image width or 20\% of its
height. We then project the ball centers and 13 court landmarks onto the camera
image plane to form the 2D training inputs.

\paragraph{Seeds and splits.}
Each candidate rally is generated with a unique deterministic seed. After
retaining 30{,}000 valid rallies, we use a fixed rally-level split of 21{,}000
training, 3{,}000 validation, and 6{,}000 test trajectories before camera or
window sampling.

\section{Geometric ODE Fitting Baseline}
\label{app:geom-ode}

This appendix describes the geometric ODE fitting baseline used in
Table~\ref{tab:abl-ode}. It is a training-free post-processing step that applies
the same flight model as ETR but replaces every network-predicted or guarded
component with a geometric heuristic. Events are detected directly from the raw
3D trajectory produced by the backbone: bounces are local minima in the
vertical coordinate $z$, and racket hits are turning points in $x$. A
segment-wise gravity--drag model is then fit to the resulting free-flight
segments. The baseline uses no BHNet event predictions, no ground anchors at
bounces, and no applicability or acceptance guards, isolating the contribution
of each of these components in the full ETR pipeline.

\section{Implementation and Training Details}
\label{app:impl}

Sections~\ref{sec:architecture} and~\ref{sec:exp-setup} present the model and
overall training procedure. This appendix provides the complete configuration
used to train and evaluate PhysLift and the learning-based baselines. ETR
settings are given separately in Appendix~\ref{app:etr-details}.

\paragraph{Network.}
The lifting network of Section~\ref{sec:architecture} uses token dimension
$D=128$, $12$ encoder blocks, $4$ attention heads, and an MLP expansion ratio
of $4$ (hidden width $512$). Query, key, and value projections include biases,
and dropout is disabled. Rotary positional encoding uses frame timestamps
rather than indices, allowing the same weights to process the
\SI{100}{\hertz} synthetic and \SI{50}{\hertz} real sequences. The position
head $f_{\mathrm{pos}}$ and each BHNet head $f_q$ are three-layer ReLU MLPs.
Each event head has widths $128\to64\to32\to2$ and \num{10402} parameters.
The full model has \num{1.67}\,M parameters, including \num{20804} across the
two event heads.

An auxiliary spin branch adds four attention blocks and a rotation head. Its
loss is detached from the lifting features, leaving the position path of
Eq.~\ref{eq:position-loss} unchanged. The branch is unused at evaluation
because RTT provides no spin ground truth (Section~\ref{sec:exp-data}).

\paragraph{Training data pipeline.}
\begin{table}[t]
\centering
\small
\setlength{\tabcolsep}{4pt}
\begin{tabular}{@{}lcc@{}}
\toprule
& Stage 1 & Stage 2 \\
& (lifting) & (BHNet) \\
\midrule
Initialization & random & stage-1 weights \\
Trained parameters & all (\num{1.67}\,M) & event heads (\num{20804}) \\
Objective & $\mathcal{L}_{\mathrm{pos}}$ & $\tfrac{1}{2}\mathcal{L}_{\mathrm{event}}$ \\
Epochs & \num{3000} & \num{150} \\
Optimizer & Adam & Adam \\
Peak learning rate & \num{5.7e-4} & \num{3e-4} \\
Warmup (epochs) & 5 & 2 \\
Post-warmup schedule & cosine & cosine \\
Batch size per GPU & 63 & 63 \\
GPUs (DDP) & 4 & 1 \\
Effective batch size & 252 & 63 \\
Gradient-norm clip & 5.0 & 5.0 \\
EMA decay & 0.999 & 0.999 \\
\bottomrule
\end{tabular}
\caption{Optimization settings for the two training stages. Stage 2 freezes
all parameters outside BHNet and applies the event loss of
Eq.~\ref{eq:event-loss} with weight $\tfrac{1}{2}$.}
\label{tab:impl-hparams}
\end{table}
Both training stages use the same sampling procedure. Each sample is a random
contiguous window of \numrange{50}{250} rally frames containing at least one
bounce, padded to $250$ frames.

To improve the network's robustness to detection noise, we apply the following
perturbations to the 2D track: Gaussian detection jitter of \SI{2}{px}, motion
blur with probability $0.4$, per-frame dropout with probability $0.1$, and
false-positive replacement with probability $0.02$. At each bounce or racket
hit, with probability $0.5$, we simulate a temporarily frozen detector by
replacing some nearby 2D detections with the preceding detected position plus
small pixel jitter.

\paragraph{Two-stage optimization.}
Training first optimizes the lifting network under
$\mathcal{L}_{\mathrm{pos}}$, then freezes it and fine-tunes BHNet.
Table~\ref{tab:impl-hparams} gives the settings for both stages. Both use Adam
with warmup followed by cosine decay, no weight decay, and exponential moving
averages of the training weights.

For completeness, the Uplifting~\citep{kienzle2025uplifting} and
TT4D~\citep{rahmanian2026tt4d} baselines evaluated in
Section~\ref{sec:exp-sota} are trained using the same configuration as PhysLift
stage 1 reported above, including the data pipeline, epoch budget, optimizer
schedule, and hardware.

\paragraph{Computing infrastructure.}
Training and evaluation use a machine with four NVIDIA A800
\SI{80}{\giga\byte} GPUs and an AMD EPYC 7763 CPU under Ubuntu 20.04. Stage 1
takes about \SI{7}{\hour} on four GPUs; stage 2 uses one GPU. Training uses
PyTorch 2.5.1 with CUDA 12.2 in fp32, with TF32 matrix multiplication enabled.
STT generation uses MuJoCo 3.8.0~\citep{todorov2012}, and ETR uses SciPy
1.15.3. The timing in
Appendix~\ref{app:etr-details} is measured on one thread of the same CPU.

\AddToHookNext{shipout/foreground}{%
    \put(0,-10.25in){\makebox[7.75in][r]{\includegraphics[width=1.50in]{logo.png}}}%
}

\end{document}